\documentclass[10pt,journal,compsoc]{IEEEtran}

\ifdefined\pdfminorversion
\fi

\usepackage{booktabs,tabularx,array}
\usepackage[table,dvipsnames]{xcolor}

\definecolor{OVblue}{RGB}{231,240,248}
\definecolor{OVgray}{RGB}{242,244,246}

\usepackage{amsmath,amssymb,amsfonts}

\DeclareMathSizes{6.5}{6.5}{5}{5}

\usepackage{algorithmic}
\usepackage{algorithm}
\usepackage{array}
\usepackage[caption=false,font=footnotesize]{subfig}
\usepackage{textcomp}
\usepackage{url}
\makeatletter
\g@addto@macro\UrlBreaks{\do\-}
\makeatother
\usepackage{verbatim}
\usepackage{graphicx}
\usepackage[utf8]{inputenc}
\usepackage[T1]{fontenc}

\normalfont\selectfont

\usepackage{cite}
\usepackage{microtype}

\usepackage{etoolbox} 
\AtBeginEnvironment{abstract}{\let\sffamily\rmfamily}
\AtBeginEnvironment{IEEEkeywords}{\let\sffamily\rmfamily}
\usepackage[most]{tcolorbox}
\usepackage{tabularx} 
\usepackage{colortbl}  
\definecolor{lightgray}{gray}{0.96} 
\definecolor{oursblue}{RGB}{235,243,251}
\definecolor{analysisheader}{RGB}{224,234,244}
\definecolor{analysisgroup}{RGB}{246,248,251}

\definecolor{findingpink}{RGB}{254,225,221}
\definecolor{findingpinklight}{RGB}{254,244,243}
\definecolor{findingpinkframe}{RGB}{238,188,181}
\newcommand{\oursrow}{\rowcolor{oursblue}}
\newcommand{\errbar}[1]{\ensuremath{\nobreak\mbox{\normalfont\scalebox{0.75}{$\pm#1$}}}}
\newcommand{\ablstat}[2]{\mbox{$#1\errbar{#2}$}}
\newcommand{\ablval}[1]{\mbox{$#1$}}

\newtcolorbox{findingbox}[1]{
  enhanced,
  colback=findingpinklight,
  colframe=findingpinkframe,
  colbacktitle=findingpink,
  coltitle=black,
  boxrule=0.6pt,
  arc=3pt,
  left=5pt,
  right=5pt,
  top=4pt,
  bottom=4pt,
  toptitle=2pt,
  bottomtitle=2pt,
  title={#1},
  fonttitle=\small\bfseries,
  fontupper=\small,
  before skip=4pt,
  after skip=4pt
}
\usepackage[normalem]{ulem} %
\usepackage{booktabs}
\usepackage{threeparttable}
\usepackage{siunitx}  
\usepackage{multirow}
\usepackage{arydshln}  
\newcommand{\oursnote}[1]{{\mdseries\color{black!50}(#1)}} 
\newcommand{\dashmidrule}{\noalign{\vskip\aboverulesep}\hdashline\noalign{\vskip\belowrulesep}}
\usepackage{hyperref}
\hypersetup{
    colorlinks=true,
    citecolor=green, 
    linkcolor=red   
}
\usepackage{cleveref} 
\crefname{figure}{Fig.}{Figs.}
\Crefname{figure}{Fig.}{Figs.}
\crefname{table}{Table}{Tables}
\Crefname{table}{Table}{Tables}
\crefname{equation}{Eq.}{Eqs.}
\Crefname{equation}{Eq.}{Eqs.}
\crefname{section}{Section}{Sections}
\Crefname{section}{Section}{Sections}
\crefname{subsection}{Section}{Sections}
\Crefname{subsection}{Section}{Sections}
\crefname{algorithm}{Algorithm}{Algorithms}
\Crefname{algorithm}{Algorithm}{Algorithms}
\crefname{appendix}{Appendix}{Appendices}
\Crefname{appendix}{Appendix}{Appendices}
\newtheorem{theorem}{Theorem}
\newtheorem{lemma}{Lemma}
\newtheorem{proposition}{Proposition}
\newtheorem{corollary}{Corollary}
\crefname{theorem}{Theorem}{Theorems}
\Crefname{theorem}{Theorem}{Theorems}
\crefname{lemma}{Lemma}{Lemmas}
\Crefname{lemma}{Lemma}{Lemmas}
\crefname{proposition}{Proposition}{Propositions}
\Crefname{proposition}{Proposition}{Propositions}
\crefname{corollary}{Corollary}{Corollaries}
\Crefname{corollary}{Corollary}{Corollaries}
\newcommand{\DSbar}{\overline{\mathrm{DS}}}

\usepackage{float}    
\usepackage{placeins}  
\usepackage{cuted}   

\newcommand{\DNacceptederrbar}[1]{\ensuremath{\nobreak\mbox{{\fontsize{7.5}{8}\selectfont$\pm#1$}}}}
\newcommand{\DNacceptedablstat}[2]{\mbox{$#1\errbar{#2}$}}
\newcommand{\DNacceptedablbest}[2]{\ablstat{\mathbf{#1}}{#2}}
\newcommand{\DNtablebodyfont}{\rmfamily\fontsize{9}{10.5}\selectfont}
\newcommand{\DNstyle}{%
  \providecommand{\oursrow}{}%
  \renewcommand{\oursrow}{\rowcolor{oursblue}}%
  \let\errbar\DNacceptederrbar
  \let\ablstat\DNacceptedablstat
  \let\ablbest\DNacceptedablbest
  \DNtablebodyfont
  \renewcommand{\arraystretch}{1.05}%
  \setlength{\tabcolsep}{3pt}%
  \setlength{\aboverulesep}{1.5pt}%
  \setlength{\belowrulesep}{1.5pt}%
  \setlength{\heavyrulewidth}{0.6pt}%
  \setlength{\lightrulewidth}{0.35pt}%
  \setlength{\cmidrulewidth}{0.3pt}}
\newcommand{\DNwide}{\setlength{\tabcolsep}{2.6pt}}

\definecolor{DNQblue}{RGB}{231,240,248}
\definecolor{DNQgray}{RGB}{242,244,246}
\newcolumntype{U}[1]{>{\raggedright\arraybackslash}p{#1}}
\newcolumntype{Q}[1]{>{\centering\arraybackslash}p{#1}}
\newlength{\DNQnumwidth}
\newlength{\DNQnamewidth}
\newcommand{\DNQsd}[1]{\ensuremath{\nobreak\mbox{\,\normalfont\fontsize{7.2}{8}\selectfont$\pm#1$}}}

\newcommand{\DNQstyle}[2]{%
  \fontsize{9}{10.8}\selectfont
  \renewcommand{\arraystretch}{1.07}%
  \setlength{\extrarowheight}{0.9pt}%
  \setlength{\tabcolsep}{3pt}%
  \setlength{\aboverulesep}{1.5pt}%
  \setlength{\belowrulesep}{1.5pt}%
  \setlength{\heavyrulewidth}{0.65pt}%
  \setlength{\lightrulewidth}{0.35pt}%
  \setlength{\cmidrulewidth}{0.30pt}%
  \providecommand{\errbar}[1]{}%
  \let\errbar\DNQsd
  \providecommand{\oursrow}{}%
  \renewcommand{\oursrow}{\rowcolor{DNQblue}}%
  \setlength{\DNQnamewidth}{#2}%
  \setlength{\DNQnumwidth}{\dimexpr(\linewidth-\DNQnamewidth-#1\tabcolsep-#1\tabcolsep-2\tabcolsep)/#1\relax}}

\makeatletter
\long\def\DNquantcaption#1#2{%
  \begingroup
  \normalfont\fontsize{8}{9.6}\selectfont
  \par\centering\@IEEEtabletopskipstrut
  #1\\[3pt]%
  \parbox[t]{\linewidth}{\normalfont\fontsize{8}{9.6}\selectfont #2\par}%
  \par\addvspace{6pt}%
  \endgroup
  \@IEEEtablecaptionsepspace}
\long\def\DNanalysiscaption#1#2{\DNquantcaption{#1}{#2}}
\newcommand{\DNquantcaptionstyle}{\let\@makecaption\DNquantcaption}
\newcommand{\DNanalysiscaptionstyle}{\let\@makecaption\DNanalysiscaption}
\makeatother

\makeatletter
\let\DNIEEEcaption\@makecaption
\def\DNfiguretype{figure}
\long\def\@makecaption#1#2{%
  \begingroup
  \ifx\@captype\DNfiguretype
    \let\sffamily\rmfamily
  \fi
  \DNIEEEcaption{#1}{#2}%
  \endgroup}
\makeatother

\makeatletter
\patchcmd{\section}{\sffamily}{\rmfamily}{}%
  {\PackageError{DiffNeuron}{Section font patch failed}{}}
\patchcmd{\subsection}{\sffamily}{\rmfamily}{}%
  {\PackageError{DiffNeuron}{Subsection font patch failed}{}}
\patchcmd{\subsubsection}{\sffamily}{\rmfamily}{}%
  {\PackageError{DiffNeuron}{Subsubsection font patch failed}{}}
\patchcmd{\paragraph}{\normalfont}{\normalfont\rmfamily}{}%
  {\PackageError{DiffNeuron}{Paragraph font patch failed}{}}
\makeatother

\DeclareMathSizes{6.4}{6.4}{5}{5}
\definecolor{gridours}{RGB}{231,240,248}
\definecolor{gridheader}{RGB}{245,247,249}
\definecolor{gridnavy}{RGB}{0,0,0}
\newcolumntype{G}[1]{>{\raggedright\arraybackslash}p{#1}}
\newcolumntype{H}[1]{>{\centering\arraybackslash}p{#1}}
\newcommand{\GridStyle}{%
 \DNtablebodyfont
 \setlength{\parindent}{0pt}%
 \setlength{\tabcolsep}{1.2pt}%
 \renewcommand{\arraystretch}{1.035}%
 \setlength{\aboverulesep}{1.1pt}%
 \setlength{\belowrulesep}{1.1pt}%
 \setlength{\heavyrulewidth}{0.5pt}%
 \setlength{\lightrulewidth}{0.3pt}}
\newcommand{\GridCiteFont}{\mdseries\fontsize{8}{9.6}\selectfont}

\newcommand{\GridMetricFont}{\GridCiteFont}
\newcommand{\GridMissing}{\textcolor{black!50}{N/A}}
\newcommand{\GridStat}[2]{\mbox{#1\kern0.08em{\fontsize{6.4}{7.5}\selectfont$\pm$#2}}}

\newcommand{\GridHDash}{\par\vspace{5pt}\noindent\hbox to\linewidth{\color{black!35}%
 \xleaders\hbox to 3pt{\hss\vrule width 1.6pt height 0.4pt\hss}\hfill}\par\vspace{5pt}\noindent}

\begin{document}

\title{\rmfamily DiffNeuron: Decoding Latent Differential Knowledge in Vision Foundation Models}

\author{{\rmfamily\let\sffamily\rmfamily
Hongyi Gao, Chuancheng Shi, Hengzhi Chen, Kun Hu, \\
Fei Shen,
Zhiyong Wang, and Tat-Seng Chua%
\IEEEcompsocitemizethanks{%
\IEEEcompsocthanksitem This study is supported by the National Research
Foundation, Singapore under its National Large Language Models Funding
Initiative (AISG Award No: AISG-NMLP-2024-002). Any opinions, findings,
conclusions, or recommendations expressed in this material are those of the
authors and do not reflect the views of the National Research Foundation,
Singapore. Corresponding author: Fei Shen.
\IEEEcompsocthanksitem Hongyi Gao is with the School of Aerospace, Mechanical
and Mechatronic Engineering, The University of Sydney, Australia
(e-mail: \texttt{hgao0864@uni.sydney.edu.au}).
\IEEEcompsocthanksitem Chuancheng Shi, Hengzhi Chen, and Zhiyong Wang are with the School of
Computer Science, The University of Sydney, Australia
(e-mail: \texttt{\{cshi0459,hche6958\}@uni.sydney.edu.au;
zhiyong.wang@sydney.edu.au}).
\IEEEcompsocthanksitem Kun Hu is with the School of Science, Edith Cowan University, Australia
(e-mail: \texttt{k.hu@ecu.edu.au}).
\IEEEcompsocthanksitem Fei Shen and Tat-Seng Chua are with the NExT++ Research
Centre, National University of Singapore, Singapore
(e-mail: \texttt{\{shenfei29,dcscts\}@nus.edu.sg}).}%
}}

\markboth{}%
{Gao \MakeLowercase{\textit{et al.}}: Decoding Latent Differential Knowledge in Vision Models}

\IEEEtitleabstractindextext{%
\begin{abstract}

Anomaly detection (AD) identifies departures from normality, while change detection (CD) identifies changes relative to an earlier observation of the same scene.
We hypothesize that pretrained vision models encode latent differential knowledge (LDK) that distinguishes these targets from ordinary variation, and ask whether some of the same neurons carry this information in both tasks.
To test this hypothesis, DiffNeuron measures differential selectivity by comparing a unit's mean absolute activation difference on labeled targets with its mean on the background.
This criterion selects one layer per frozen backbone and ranks the native neurons in that layer separately for each dataset.
Calibration determines how many neurons to retain. At each token, the Euclidean distance between the selected activation vectors of the reference and observation gives the detection score.
We evaluate three vision models on 14 datasets spanning eight subdomains, including audio and ECG signals represented as images.
On all 12 visual datasets, the selected DINOv3-L neurons yield a higher area under the receiver operating characteristic curve (AUROC) at the token level than all neurons in the same layer.
On two additional image manipulation localization datasets, 13 neurons that recur across AD and CD transfer without reselection. They achieve pixel AUROCs of $0.675$ on CASIA v1 and $0.695$ on AutoSplice, exceeding both the full readout and the mean of equally sized random subsets. The code is available at \url{https://github.com/hongyi-lab/DiffNeuron}.

\end{abstract}

\begin{IEEEkeywords}
Anomaly Detection, Change Detection, Latent Differential Knowledge,
Sparse Readout, Vision Foundation Models.
\end{IEEEkeywords}}

\IEEEaftertitletext{\vspace{-1.5\baselineskip}}

\maketitle
\IEEEdisplaynontitleabstractindextext
\IEEEpeerreviewmaketitle

\section{Introduction}
\label{sec:intro}

\IEEEPARstart{A}{nomaly} detection (AD)~\cite{bergmann2019mvtec,item82,deng2022rd4ad} compares an observation with a normal reference, while change detection (CD)~\cite{daudt2018fcef,chen2021bit,item11} compares two observations of the same scene over time.
Both tasks require a detector to distinguish a meaningful difference from ordinary variation. In building change detection~\cite{chen2020levir,ji2018whu,shen2021s2looking}, for example, new construction and seasonal changes in vegetation may both alter a satellite image, but only the construction belongs in the change mask.
We hypothesize that pretrained vision models~\cite{awais2025foundation,oquab2024dinov3,radford2021clip} encode latent differential knowledge (LDK) that makes such distinctions possible. We ask whether some of the same neurons carry this information when the reference changes from a normal example to an earlier view of a scene.

\begin{figure}[t]
\centering
\includegraphics[width=0.98\linewidth]{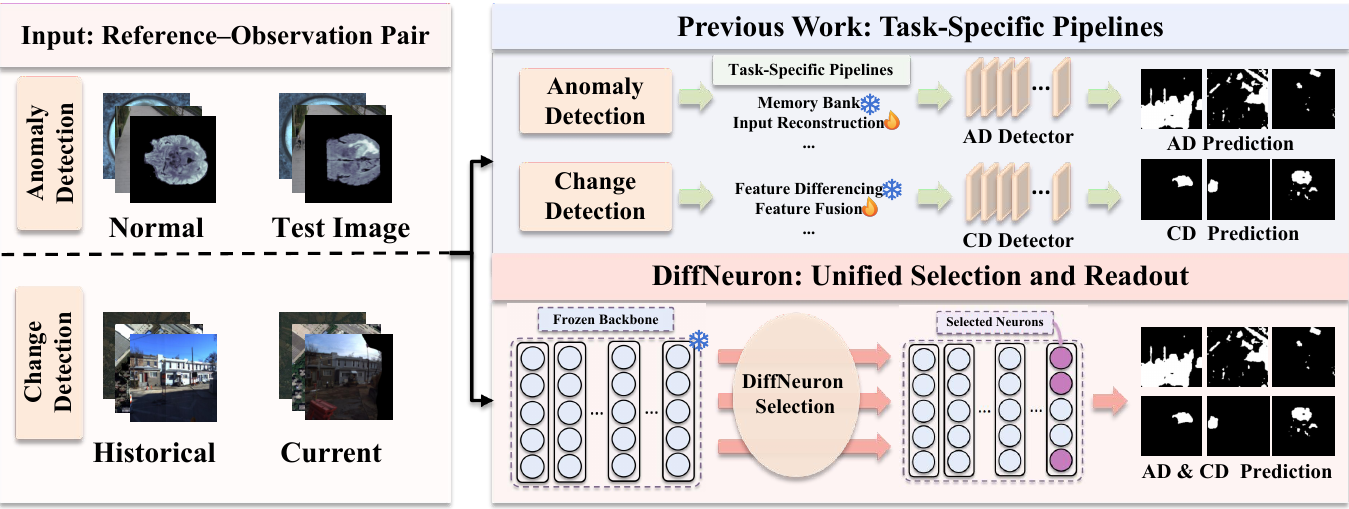}
\vspace{-0.3cm}
\caption{\textbf{Separate AD and CD pipelines} and the shared DiffNeuron readout.}
\label{fig:prior_architectures}
\vspace{-0.4cm}
\end{figure}

Existing AD~\cite{item82,deng2022rd4ad,jeong2023winclip} and CD~\cite{daudt2018fcef,chen2021bit,zhou2024anychange} methods differ in how they turn a reference comparison into a detection score (\cref{fig:prior_architectures}, top).
AD methods~\cite{deng2022rd4ad,item82,liu2023simplenet,lee2022cfa,damm2025anomalydino} characterize normal appearance and score departures from it. PaDiM~\cite{defard2021padim} estimates the distribution of normal features at each spatial location, and PatchCore~\cite{item82} scores a test patch by its distance to stored normal descriptors.
Supervised CD methods~\cite{chen2021bit,bandara2022changeformer,daudt2018fcef,lei2021hpcfnet,park2022simsac} fuse features from two observations of a scene and use annotated change masks to learn which spatial differences to retain.
Pretrained vision models~\cite{radford2021clip,item1,oquab2024dinov3} provide features for either comparison~\cite{jeong2023winclip,zhou2024anomalyclip,zhou2024anychange,item11}, but the final patch score or change mask combines responses from many units.
A detector can therefore localize a target even when some of its units also respond strongly to background variation. Its output leaves open which units distinguish the target and whether those units remain informative under both reference conditions.

\looseness=-1
\looseness=-1
Prior studies characterize individual units through their association with visual concepts or task labels~\cite{bau2017networkdissection,kim2018tcav,item47,dou2026dna,li2026lake,kan2026v}.
Network Dissection~\cite{bau2017networkdissection} links units to concepts by measuring the overlap between their activation maps and annotated regions, and discriminative neural anchors (DNA)~\cite{dou2026dna} use a fitted linear classifier to identify units sensitive to forgery.
In AD and CD, the question is how the response of a unit changes between two related inputs. For example, a unit sensitive to metal texture may respond across an intact surface in both a normal reference and a test image. Such a unit would help localize a scratch if its response changed more at the scratch than across intact regions under different lighting.
We examine this property in the hidden units of a Transformer~\cite{dosovitskiy2021vit} block's multilayer perceptron (MLP), which we call native neurons. If this sensitivity is concentrated in a subset of native neurons, restricting the readout to those neurons should improve target discrimination. If it is shared across reference conditions, independent selection on AD and CD datasets should recover some of the same neurons.

For that, we introduce DiffNeuron, a method for selecting and reading out native neurons in a frozen vision model (\cref{fig:prior_architectures}, bottom).
For each unit, we compute the mean absolute activation difference between the reference and the observation separately on labeled targets and on the background. We define differential selectivity as the normalized contrast between these two means.
DiffNeuron first applies this criterion to the output channels of candidate layers to select one operating layer per backbone. Within that fixed layer, it ranks the native MLP neurons by their selectivity on each dataset's labeled calibration examples.
For each ranking, we evaluate a range of neuron budgets and retain the smallest subset whose calibration score is within a prescribed tolerance of the maximum.
At inference, the Euclidean distance between the selected activation vectors of the reference and the observation gives the detection score at each token.
We evaluate DiffNeuron using DINOv3~\cite{oquab2024dinov3}, DINOv2~\cite{item1}, and CLIP~\cite{radford2021clip} on 14 datasets spanning eight subdomains.
The inputs include images~\cite{chen2020levir,bergmann2019mvtec,bao2024bmad}, video~\cite{luo2017revisit}, and image representations of sound~\cite{nishida2025dcase} and ECG signals~\cite{item135}.
On all 12 visual datasets, the area under the receiver operating characteristic curve (AUROC), measured over tokens, is higher for the selected neurons than for all neurons in the same DINOv3-L layer (\cref{sec:exp-ablation}).
Independent selection for AD and CD identifies 13 recurrent DINOv3-L neurons. Applied without reselection to CASIA v1~\cite{dong2013casia} and AutoSplice~\cite{jia2023autosplice}, these neurons outperform the full readout and the mean of equally sized random subsets on both image manipulation localization datasets.
The main contributions are summarized as follows:
\begin{itemize}
    \item We formulate the LDK hypothesis and make it testable by asking which native neurons distinguish target regions from the background under two different reference conditions.

    \item We introduce DiffNeuron, which uses labeled calibration examples to select a sparse set of native neurons in a frozen backbone and reads their activation differences with a Euclidean distance.

    \item We evaluate sparse readout across 14 datasets and test whether neurons that recur under both reference conditions also support image manipulation localization without reselection.
\end{itemize}

\section{Related Work}
\label{sec:related}
\label{sec:rw}

\subsection{Anomaly Detection}
\label{sec:rw-ad}

Anomaly detection methods differ in how they represent normal observations and measure departures from them.
Reconstruction models~\cite{gong2019memae} score anomalies by input reconstruction error, while prediction models~\cite{liu2018futureframe} use the error in predicting a future frame.
Distillation methods~\cite{salehi2021mkd,deng2022rd4ad} compare teacher and student features. SimpleNet~\cite{liu2023simplenet} learns from synthetic anomalies, while pretext methods~\cite{wang2022jigsaw} learn by solving a proxy task.
Video anomaly detectors~\cite{luo2021sparsevad}, detectors of anomalous machine sounds~\cite{nishida2025dcase}, and ECG anomaly detectors~\cite{zhou2019beatgan,matias2021ecgvae,verardo2024fmmhead,item183} also model normal behavior.
In pretrained feature spaces, PaDiM~\cite{defard2021padim} models normal patch distributions, PatchCore~\cite{item82} stores representative descriptors, and CFA~\cite{lee2022cfa} adapts patch features using normal descriptors as references.
AnomalyDINO~\cite{damm2025anomalydino} matches DINOv2 patches to a few normal examples, while SubspaceAD~\cite{subspacead2026} measures distance from a normal feature subspace.
WinCLIP~\cite{jeong2023winclip} and AnomalyCLIP~\cite{zhou2024anomalyclip} describe normality and abnormality through fixed and learned text prompts, respectively.
However, these methods provide little evidence about which individual neurons distinguish anomalies from ordinary variation among normal samples.

\subsection{Change Detection}
\label{sec:rw-cd}

Change detection methods compare observations of the same scene over time using features learned from labeled pairs or representations from pretrained models.
With labeled image pairs, Siamese convolutional networks~\cite{daudt2018fcef} fuse spatial features, BIT~\cite{chen2021bit} models interactions between tokens from the two observations, and ChangeFormer~\cite{bandara2022changeformer} decodes changes from multiscale features.
For street scenes, HPCFNet~\cite{lei2021hpcfnet} fuses paired feature channels, while SimSaC~\cite{park2022simsac} uses dense correspondence to handle imperfect alignment.
Deep change vector analysis~\cite{saha2019dcva} compares selected features from a pretrained CNN without change labels.
The Segment Anything Model (SAM)~\cite{kirillov2023sam} generates masks, and AnyChange~\cite{zhou2024anychange} uses these masks to delineate candidate regions without further training. DynamicEarth~\cite{item11} and AdaptOVCD~\cite{dou2026adaptovcd} study open-vocabulary change detection in remote sensing, while ZeroSCD~\cite{kannan2024zeroscd} and GeSCF~\cite{kim2025gescf} reuse pretrained models for street scenes.
However, these methods use earlier observations of the same scene as references, leaving open whether their scoring rules also work with normal exemplars in AD.

\subsection{Pretrained Vision Models}
\label{sec:rw-models}

Pretrained vision models~\cite{awais2025foundation} provide reusable representations whose properties depend on both the training objective and the backbone architecture.
Vision Transformers~\cite{dosovitskiy2021vit} encode image patches as tokens and update them through a sequence of attention and MLP blocks.
DINOv2~\cite{item1} and DINOv3~\cite{oquab2024dinov3} learn image and patch features from unlabeled images. DINOv3 adds Gram anchoring to preserve dense feature quality during extended training.
CLIP~\cite{radford2021clip} uses a contrastive objective to align images with their accompanying text.
Beyond Transformers, ResNet~\cite{he2016resnet} exposes channels in residual convolutional blocks, while VMamba~\cite{liu2024vmamba} aggregates spatial context through selective scanning in two dimensions.
In object detection, YOLO11~\cite{jocher2024yolo11} combines convolutions with attention, and RT-DETRv2~\cite{lv2024rtdetrv2} processes backbone features with a hybrid encoder and a Transformer decoder.
However, these models offer little guidance on choosing a layer and a small set of native units for reference comparisons when the backbone or pretraining objective changes.

\begin{figure*}[t]
\centering
\includegraphics[width=\linewidth]{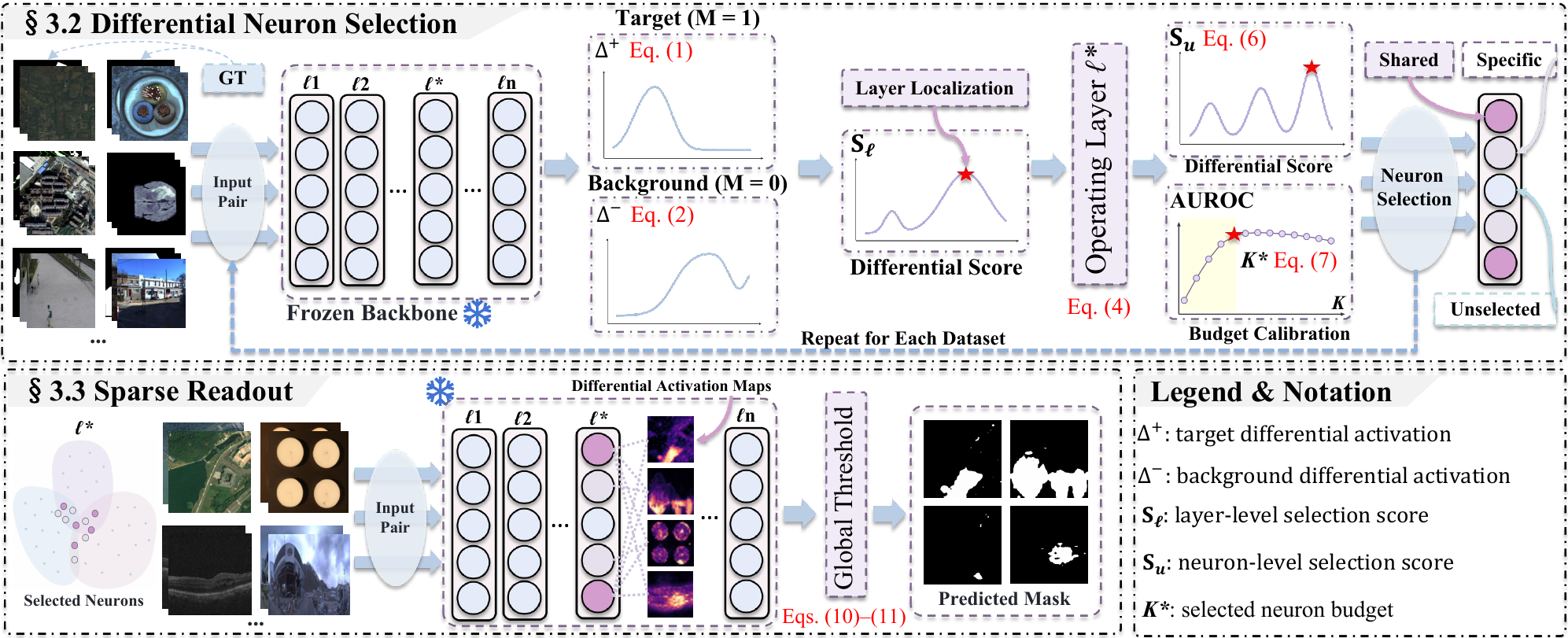}
\caption{\textbf{Neuron selection and inference in DiffNeuron.} Target ($M=1$) and background ($M=0$) means $\Delta^{+}$ and $\Delta^{-}$ identify one layer per backbone (\cref{eq:target-mean,eq:context-mean}). The dashed loop ranks neurons and sets $K^*$ per dataset. At inference, a fixed threshold on token $\ell_2$ distances in the frozen backbone gives the mask.}
\label{fig:architecture}
\vspace{-0.3cm}
\end{figure*}

\subsection{Latent Knowledge}
\label{sec:rw-latent}

Latent knowledge studies~\cite{shi2025culturebench,shi2026correct,shi2026evaluating} examine capabilities encoded in internal representations that model outputs only partly reveal.
Network Dissection~\cite{bau2017networkdissection} maps units to concepts, concept activation vectors~\cite{kim2018tcav} measure sensitivity to those concepts, and sparse autoencoders~\cite{item47} extract interpretable features.
Studies of cultural knowledge~\cite{shi2025culturebench} and model safety~\cite{shi2026tracerouter,shi2026tracerouter++,zhang2026transfers,shi2026targetedinterpretablesafetyneuron} link specific units or pathways to behavior across contexts and languages.
In visual forensics, DNA~\cite{dou2026dna} identifies neurons sensitive to image forgery, Beyond Surface Artifacts~\cite{dou2026beyond} traces forgery cues across modalities, and V-FIND~\cite{kan2026v} uses sparse neuron activations to classify videos.
LAKE~\cite{li2026lake} uses a few normal examples to identify neurons sensitive to anomalies in vision and language models.
However, these studies leave open whether neurons selected for detecting anomalies relative to a normal reference also recur when the same backbone is calibrated to detect scene changes relative to an earlier observation.

\section{Methodology}
\label{sec:method}

\subsection{Overview}

DiffNeuron uses a sparse set of native neurons in a frozen backbone $\Phi$ to detect changes or anomalies in an observation $I_B$ relative to a reference $I_A$ (\cref{fig:architecture}).
The reference is an earlier observation of the same scene in CD and a normal sample or fixed normal prototype in AD.
Differential selectivity (DS) compares a unit's mean absolute activation difference between the two inputs on labeled targets and on the background.
Using a small labeled pool, we score layers by the DS of their output channels and fix one operating layer $\ell^*$ per backbone.
On a separate calibration pool for each dataset, we rank neurons in $\ell^*$ by DS and retain the smallest set $\mathcal N^*$ whose AUROC falls within a preset tolerance of the maximum across candidate budgets (\cref{sec:method-selection,alg:differential-selection}).
At inference, the Euclidean distance between the selected activation vectors gives a score at each token.
We pool token scores into a single sample score or upsample them and apply a calibrated threshold to obtain a dense mask (\cref{sec:method-readout,alg:sparse-readout}).
Because each backbone uses one layer across datasets, neurons repeatedly selected for both AD and CD are candidates for shared LDK (\cref{sec:exp-sharing}).

\subsection{Differential Neuron Selection}
\label{sec:method-selection}

We use differential selectivity to choose one operating layer $\ell^*$ per backbone and to rank the native neurons in that layer separately for each dataset.
Calibration AUROC then determines how many of the ranked neurons to retain in the dataset's readout set $\mathcal N^*$.

\noindent\textbf{Notation.}
Let $\mathcal D_{\mathrm{layer}}$ denote the layer-localization pool and
$\mathcal D_{\mathrm{cal}}$ the calibration pool of the dataset at hand. The
formulas below are the same for both, so we write a pool as $N$ labeled
pairs $(I_{A,i},I_{B,i})$, $i=1,\ldots,N$. The backbone encodes the two
inputs of a pair separately, and $R\in\{A,B\}$ indexes the reference and
observation sides. Every input yields $P$ spatial tokens, indexed by
$p=1,\ldots,P$, on the same grid at every layer. Let $\mathcal L$ be the
set of candidate layer indices, where a larger index means a deeper
layer. For $\ell\in\mathcal L$, the matrix
$\mathbf Z_{R,i}^{\ell}\in\mathbb R^{P\times D}$ is the output of block
$\ell$ for side $R$ of pair $i$, with one row per token and one column
per channel. We denote by $Z_{R,i,c}^{\ell}(p)$ its entry at token $p$
and channel $c$, $c=1,\ldots,D$.

\noindent\textbf{Target and Background Entries.}
Selection needs to know which differences belong to the target. This
information comes from the ground-truth annotation and is not learned.
For a visual dataset, the annotation mask is reduced to the token grid, which
gives a label $M_i(p)\in\{0,1\}$ for token $p$ of pair $i$.
The label is $M_i(p)=1$ if the token lies in the target and $M_i(p)=0$ if it lies in
the background. For audio and ECG, only a sample-level label
$y_i\in\{0,1\}$ is available, where $y_i=1$ means that observation $i$
contains the target. All tokens of the pair then take this label,
$M_i(p)=y_i$. In both cases, pair--token entries with $M=1$ are called
target entries and those with $M=0$ background entries, so the definitions
below do not depend on the form of the label.

\noindent\textbf{Differential Selectivity.}
DS measures whether the reference--observation difference of a unit is
larger on target entries than on background entries. We define it once for
a generic unit and then apply it to channels and to neurons. Let
$X_i(p)\geq0$ be the absolute reference--observation difference of the
unit at token $p$ of pair $i$, and let $\mathbf X=[X_i(p)]_{i,p}$ and
$\mathbf M=[M_i(p)]_{i,p}$ collect these values over the pool.
The target and background means of the unit are
\begingroup\displaywidowpenalty=0
\begin{align}
\Delta^{+}(\mathbf X;\mathbf M)
&=
\frac{\sum_{i=1}^{N}\sum_{p=1}^{P}M_i(p)X_i(p)}
{\sum_{i=1}^{N}\sum_{p=1}^{P}M_i(p)+\epsilon},
\label{eq:target-mean}\\
\Delta^{-}(\mathbf X;\mathbf M)
&=
\frac{\sum_{i=1}^{N}\sum_{p=1}^{P}[1-M_i(p)]X_i(p)}
{\sum_{i=1}^{N}\sum_{p=1}^{P}[1-M_i(p)]+\epsilon},
\label{eq:context-mean}
\end{align}
\endgroup
where $\epsilon>0$ avoids division by zero. DS is their difference
divided by their sum:
\begin{equation}
\operatorname{DS}(\mathbf X;\mathbf M)=
\frac{\Delta^{+}-\Delta^{-}}
{\Delta^{+}+\Delta^{-}+\epsilon}.
\label{eq:selectivity}
\end{equation}
DS is positive exactly when the target mean exceeds the background mean.
Since both means are nonnegative, it also lies strictly between $-1$
and $1$: $-1<\operatorname{DS}(\mathbf X;\mathbf M)<1,
\operatorname{DS}(\mathbf X;\mathbf M)>0
\ \Longleftrightarrow\
\Delta^{+}>\Delta^{-}.$
The division by the sum removes the overall magnitude of the unit:
multiplying $\mathbf X$ by a positive constant leaves DS unchanged up to
$\epsilon$. Units with large and small activations, including units from
different layers, are therefore compared on the same scale.

\looseness=-1
\noindent\textbf{Operating-Layer Localization.}
We first choose the layer to read from. Layers are compared on their
block outputs, which have the same width $D$ at every depth. For channel $c$
of layer $\ell$, the absolute difference at token $p$ of pair $i$ is
$\Delta_{\ell,i,c}^{\mathrm{ch}}(p)=
|Z_{B,i,c}^{\ell}(p)-Z_{A,i,c}^{\ell}(p)|$.
Let $\boldsymbol\Delta_{\ell,c}^{\mathrm{ch}}=
[\Delta_{\ell,i,c}^{\mathrm{ch}}(p)]_{i,p}$ collect these differences
over $\mathcal D_{\mathrm{layer}}$. The channel score is
$d_{\ell,c}=\operatorname{DS}(\boldsymbol\Delta_{\ell,c}^{\mathrm{ch}};\mathbf M)$,
and $[d_{\ell,c}]_{+}=\max(d_{\ell,c},0)$ keeps only a preference for the
target. A layer is scored by its strongest channels. Let $\mathcal C_\ell$ be the set of the top-$m$ channels of
layer $\ell$ ranked by $[d_{\ell,c}]_{+}$. The differential score of layer $\ell$ is
$S_\ell=m^{-1}\sum_{c\in\mathcal C_\ell}[d_{\ell,c}]_{+}$.
With $S_{\max}=\max_{\ell'\in\mathcal L}S_{\ell'}$, we select
\begin{equation}
\ell^*=\max\!\left\{
\ell\in\mathcal L:
S_\ell\geq(1-\delta_\ell)S_{\max}
\right\}.
\label{eq:layer-selection}
\end{equation}
The tolerance $\delta_\ell\in[0,1)$ treats every layer whose score is
within a fraction $\delta_\ell$ of the best as equally good, and the
outer maximum takes the deepest of them. The index $\ell^*$ is computed
once for each backbone and is then used for every dataset. Block-output
channels are used only in this step.

\begin{algorithm}[t]
\caption{Differential Neuron Selection}
\label{alg:differential-selection}
\small
\begin{algorithmic}[1]
\REQUIRE Frozen backbone $\Phi$; labeled pools
$\mathcal D_{\mathrm{layer}}$ and $\mathcal D_{\mathrm{cal}}$;
candidate layers $\mathcal L$ and budgets $\mathcal K$; fixed settings
in \cref{sec:exp-impl}
\ENSURE Operating layer $\ell^*$; neuron set $\mathcal N^*$;
dense-detection threshold $\tau^*$
\STATE On $\mathcal D_{\mathrm{layer}}$, score each layer by the mean DS of
its top-$m$ output channels and fix the deepest near-best layer
$\ell^*$ (\cref{eq:layer-selection})
\STATE On $\mathcal D_{\mathrm{cal}}$, extract native activations
at $\ell^*$ and rank the neurons by nonnegative DS
(\cref{eq:neuron-selection})
\STATE For each candidate budget, evaluate the top-ranked neurons with
the distance readout and calibration AUROC
\STATE Retain the smallest near-best budget $K^*$ and its neuron set
$\mathcal N^*$ (\cref{eq:sparse-set})
\STATE For dense detection, choose the global threshold $\tau^*$ that
maximizes calibration F1 (\cref{eq:threshold-selection})
\STATE Fix the layer, neurons, and threshold before evaluation
\RETURN $\ell^*,\mathcal N^*$ and, for dense detection, $\tau^*$
\end{algorithmic}
\end{algorithm}

\noindent\textbf{Native-Neuron Ranking.}
At layer $\ell^*$, we move from channels to the units that are finally
read: the native neurons of the MLP in that block. A Transformer
MLP~\cite{dosovitskiy2021vit} expands its input from width $D$ to a
larger width $U$, applies a nonlinearity, and projects back to width
$D$. The native neurons are the $U$ units after the nonlinearity and
before the down projection. From here on, all quantities are taken at
layer $\ell^*$, and we omit the layer superscript. For side $R$ of pair
$i$, let $\mathbf V_{R,i}\in\mathbb R^{P\times D}$ be the MLP input,
$\mathbf W_{\mathrm{up}}\in\mathbb R^{D\times U}$ the up-projection
matrix, and $\mathbf b_{\mathrm{up}}\in\mathbb R^{U}$ its bias vector.
The native activation matrix is
\begin{equation}
\mathbf H_{R,i}
=
\sigma\!\left(
\mathbf V_{R,i}\mathbf W_{\mathrm{up}}
+\mathbf 1_P\mathbf b_{\mathrm{up}}^{\top}
\right),
\label{eq:mlp-activation}
\end{equation}
where $\sigma$ is the elementwise GELU~\cite{hendrycks2016gelu} or
QuickGELU~\cite{radford2021clip} of the backbone, and the all-ones
vector $\mathbf 1_P\in\mathbb R^P$ copies the bias to every token. The
matrix $\mathbf H_{R,i}\in\mathbb R^{P\times U}$ has one column per
native neuron, indexed by $u=1,\ldots,U$. We denote by $H_{R,i,u}(p)$
the activation of neuron $u$ at token $p$.
We read native neurons because the pretrained model already computes
them. Selecting a neuron means selecting a column of
$\mathbf H_{R,i}$, and no parameters are trained. Throughout the paper,
sparsity means keeping a small number $K\ll U$ of
native neurons, not learning a sparse code. Learned dictionaries
such as sparse autoencoders~\cite{item47} can give more specific
features, but they require training an additional model on top of the
backbone. Our setting does not train any additional model. A native neuron may also respond
to more than one visual pattern. DS does not require otherwise. It only
asks whether the reference--observation difference of the neuron is
larger on target entries than on background entries.
\Cref{sec:exp-deeper} shows such response maps on CD and AD
examples. We do not assume that the selected neurons form a unique or
basis-independent decomposition.
The absolute difference of neuron $u$ at token $p$ of pair $i$ is
$\Delta_{i,u}^{\mathrm{neu}}(p)=|H_{B,i,u}(p)-H_{A,i,u}(p)|$.
Let $\boldsymbol\Delta_u^{\mathrm{neu}}=
[\Delta_{i,u}^{\mathrm{neu}}(p)]_{i,p}$ collect them over
$\mathcal D_{\mathrm{cal}}$. The differential score of neuron $u$ is
\begin{equation}
S_u=
\operatorname{DS}\!\left(
\boldsymbol\Delta_u^{\mathrm{neu}};\mathbf M
\right).
\label{eq:neuron-selection}
\end{equation}
A value $S_u>0$ means that neuron $u$ differs more between reference and
observation on target entries than on background entries. The score is
computed for all $U$ neurons, and the neurons are ranked by
$[S_u]_{+}=\max(S_u,0)$ in decreasing order. Sparsity then comes from
keeping only the highest-ranked ones.

\begin{algorithm}[t]
\caption{Sparse Readout}
\label{alg:sparse-readout}
\small
\begin{algorithmic}[1]
\REQUIRE Test pair $(I_A,I_B)$; frozen backbone $\Phi$; calibrated
$\ell^*,\mathcal N^*$ and dense-detection threshold $\tau^*$; fixed
audio/ECG quantile $q$
\ENSURE Dense predicted mask $\widehat{\mathbf M}$ or sample-level score $s$
\STATE Encode the reference, or reuse the stored prototype activations
\STATE Encode the observation separately with the same frozen backbone
\STATE Extract native activations at layer $\ell^*$ and keep the
neurons in $\mathcal N^*$
\STATE Compute the token responses (\cref{eq:readout}) and convert them
to the final score (\cref{eq:task-score})
\STATE For dense detection, apply the fixed global threshold
(\cref{eq:global-threshold}); otherwise keep the scalar score
\RETURN $\widehat{\mathbf M}$ for dense detection, or $s$ for sample-level detection
\end{algorithmic}
\end{algorithm}

\noindent\textbf{Neuron-Budget Calibration.}
The ranking gives an order but not a cut-off. With too few neurons, the
readout misses part of the target. With too many, neurons with weak or
no target preference enter the distance. We therefore choose the number
of neurons, called the neuron budget $K$, by the detection performance that the
readout reaches on $\mathcal D_{\mathrm{cal}}$.
For each candidate budget $K\in\mathcal K$, let $\mathcal N_K$ be the
set of the $K$ highest-ranked neurons, and let
$\mathbf H_{R,i,\mathcal N_K}(p)\in\mathbb R^{K}$ be the vector of their
activations at token $p$. Token $p$ of pair $i$ receives the response
$r_{K,i}(p)=\|\mathbf H_{B,i,\mathcal N_K}(p)
-\mathbf H_{A,i,\mathcal N_K}(p)\|_2$.
This is the same distance as the final readout in \cref{eq:readout}.
Let $A_{\mathrm{cal}}(K)$ be the AUROC~\cite{fawcett2006roc} of these
responses on $\mathcal D_{\mathrm{cal}}$. Visual datasets compute it over
all calibration tokens against the token labels. Audio and ECG datasets
first reduce the token responses of each sample to one score with a
fixed upper quantile $q\in(0,1)$, as in \cref{eq:task-score}, and compute
it over samples. With
$A_{\max}=\max_{K'\in\mathcal K}A_{\mathrm{cal}}(K')$, we keep the
smallest budget whose AUROC is close to the best:
\begin{equation}
K^*=\min\!\left\{
K\in\mathcal K:
A_{\mathrm{cal}}(K)\geq(1-\delta_K)A_{\max}
\right\}.
\label{eq:sparse-set}
\end{equation}
Here $\delta_K\in[0,1)$ is the tolerance, and the selected set is
$\mathcal N^*=\mathcal N_{K^*}$. The neuron order thus comes from DS,
and the budget comes from calibration AUROC.

\noindent\textbf{Per-Dataset Selection and Shared Neurons.}
The layer $\ell^*$ is fixed for the backbone. The ranking, the budget,
and the threshold of \cref{sec:method-readout} are computed separately
for each dataset from its own calibration pool. Let $\mathcal N_t^*$ denote
the set selected for dataset $t$. All sets index the same $U$ neurons
and can be compared directly. A neuron that is stably selected across calibration resamples on at least one CD dataset and one AD dataset is a
shared neuron. A neuron selected only within CD or only within AD is task-specific. These are
the ``Shared'' and ``Specific'' groups in \cref{fig:architecture}.
\Cref{sec:exp-sharing} gives the exact recurrence criterion, measures how
often neurons recur, and tests whether shared neurons can be reused.
Fixed settings and dataset-specific budget choices are given in
\cref{sec:exp-impl}.

\subsection{Sparse Readout}
\label{sec:method-readout}

The readout turns the selected neurons into a detection result for a
test pair. It uses only quantities fixed during calibration: the layer
$\ell^*$, the neuron set $\mathcal N^*$, and, for masks, the threshold
$\tau^*$. No test label, parameter update, or additional detector is
involved.

\noindent\textbf{Differential Activation Maps.}
For a test pair, we omit the pair index $i$. The frozen backbone gives
the native activations $\mathbf H_A$ and $\mathbf H_B$ through
\cref{eq:mlp-activation}. When AD uses a normal prototype instead of a
single reference image, $\mathbf H_A$ is the activation matrix of the
prototype, which is computed once and reused for every test
observation. For each selected neuron $u\in\mathcal N^*$, the
differences $\Delta_u^{\mathrm{neu}}(p)=|H_{B,u}(p)-H_{A,u}(p)|$ over
all tokens form one differential activation map. The token response
combines these $K^*$ maps by their Euclidean norm:
\begin{equation}
\begin{aligned}
r(p)&=
\left\|
\mathbf H_{B,\mathcal N^*}(p)
-\mathbf H_{A,\mathcal N^*}(p)
\right\|_2\\
&=
\Bigl(\sum_{u\in\mathcal N^*}
\Delta_u^{\mathrm{neu}}(p)^2\Bigr)^{1/2}.
\end{aligned}
\label{eq:readout}
\end{equation}
The readout therefore aggregates the same per-neuron differences that
DS ranked during selection, restricted to the selected neurons.

\begin{samepage}
\noindent\textbf{Score Map and Global Threshold.}
Let $\mathbf r=[r(1),\ldots,r(P)]^\top$ contain the token responses.
The form of the final score depends on the required output:
\begin{equation}
\begin{aligned}
\mathbf s&=\operatorname{Upsample}(\mathbf r),
&& \text{dense},\\
s&=\max_{p}r(p),
&& \text{image-/frame-level},\\
s&=\operatorname{Quantile}_{q}
\!\left(\{r(p)\}_{p=1}^{P}\right),
&& \text{audio/ECG}.
\end{aligned}
\label{eq:task-score}
\end{equation}
\end{samepage}%
Dense detection interpolates the token responses to the evaluation grid
and gives a score map $\mathbf s$. Image-level and frame-level detection
need one score per input and take the largest token response. Audio and
ECG detection take a fixed upper quantile of the token responses, which
gives one score per recording or beat.
A mask requires a threshold. We use one global threshold per dataset,
chosen on the calibration pool before inference. Let $\mathcal T$ be the
set of candidate thresholds, taken as quantiles of the calibration
scores (\cref{sec:exp-impl}). Let $F_{1,\mathrm{cal}}(\tau)$ be the
F1 score~\cite{vanrijsbergen1979information} of the calibration masks
obtained with threshold $\tau$. We fix
\begin{equation}
\tau^*
=
\arg\max_{\tau\in\mathcal T}F_{1,\mathrm{cal}}(\tau).
\label{eq:threshold-selection}
\end{equation}
For location $\mathbf x$ on the evaluation grid, let $s(\mathbf x)$ be
the corresponding entry of $\mathbf s$. The predicted mask
$\widehat{\mathbf M}$ has entries
\begin{equation}
\widehat M(\mathbf x)
=
\mathbb I\!\left[s(\mathbf x)>\tau^*\right],
\label{eq:global-threshold}
\end{equation}
where $\mathbb I[\cdot]$ is the indicator function. Datasets that need only
a score return $s$ directly. No decoder, per-image threshold, or
test-time optimization is used.

\noindent\textbf{Properties of the Readout.}
Two properties follow directly from the form of \cref{eq:readout}. They
state what selection removes from the score, and how much a change in
the activations can alter the result.
First, selection only removes terms from the distance. Let
$\mathbf g(p)=\mathbf H_B(p)-\mathbf H_A(p)\in\mathbb R^{U}$ be the
activation difference over all native neurons at token $p$, and let
$\mathcal N^{*c}$ be the complement of $\mathcal N^*$ among the $U$
neurons. Then
\begin{equation}
\|\mathbf g(p)\|_2^2
=r(p)^2+\|\mathbf g_{\mathcal N^{*c}}(p)\|_2^2.
\label{eq:energy-decomposition}
\end{equation}
The squared full-readout distance is the squared selected response plus
the contribution of the unselected neurons, and selection discards
exactly this second term.
Second, the response is stable under perturbations of the activations,
such as those caused by input corruptions. Suppose the difference
changes to $\widetilde{\mathbf g}(p)=\mathbf g(p)+\mathbf e(p)$, and let
$\widetilde r(p)=\|\widetilde{\mathbf g}_{\mathcal N^*}(p)\|_2$.
The reverse triangle inequality gives
\begin{equation}
|\widetilde r(p)-r(p)|
\leq\|\mathbf e_{\mathcal N^*}(p)\|_2
\leq\|\mathbf e(p)\|_2.
\label{eq:perturbation-bound}
\end{equation}
The response changes by no more than the part of the perturbation that
falls on the selected neurons. Both relations hold for the exact
post-activation vectors and do not require the reference and
observation to share a local linear response regime.
The same bound carries over to the mask. Suppose
$\|\mathbf e_{\mathcal N^*}(p)\|_2\leq\eta$ for every token, where
$\eta\geq0$. Bilinear upsampling uses nonnegative weights summing to
one, so the perturbed score map satisfies
$|\widetilde s(\mathbf x)-s(\mathbf x)|\leq\eta$. Consequently,
\begin{equation}
|s(\mathbf x)-\tau^*|>\eta
\ \Longrightarrow\
\widetilde M(\mathbf x)=\widehat M(\mathbf x),
\label{eq:mask-stability}
\end{equation}
where $\widetilde M(\mathbf x)
=\mathbb I[\widetilde s(\mathbf x)>\tau^*]$ uses the same threshold.
A prediction can flip only where the score lies within $\eta$ of the
threshold. This bound is stated in activation space. It does not by
itself bound the effect of a given input corruption, which
\cref{sec:exp-deeper-analysis} measures empirically.

\begin{figure}[t]
\centering
\includegraphics[width=0.9\linewidth]{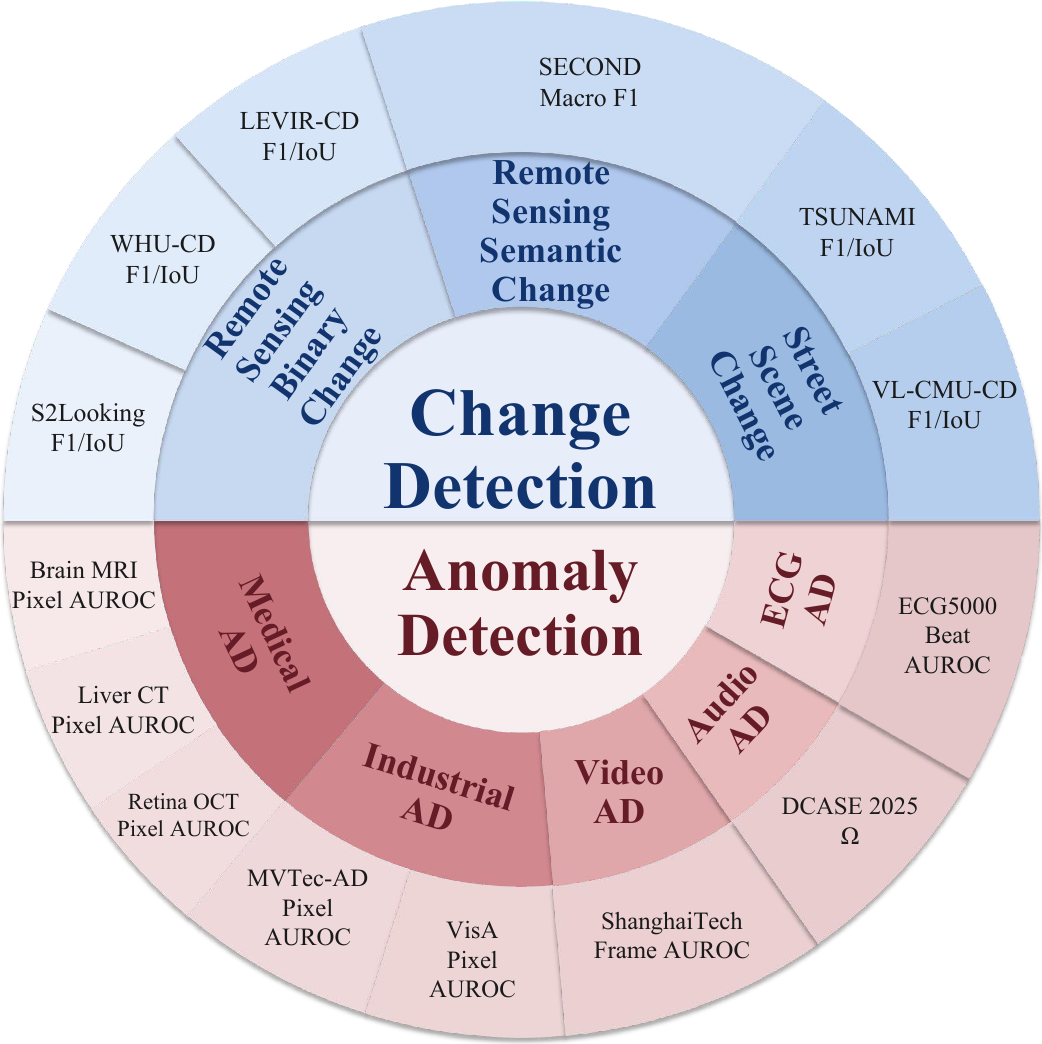}
\caption{\textbf{Metrics for six CD and eight AD datasets} (eight subdomains and three models).}
\vspace{-0.3cm}
\label{fig:evaluation-scope}
\end{figure}

\section{Experiments}
\label{sec:exp}

\begin{table*}[p]
\newcommand{\DNdatasetname}[1]{\textcolor{black!65}{\mdseries\itshape #1}}
\noindent%
\begin{minipage}[t]{\dimexpr(\textwidth-\columnsep)/2\relax}
\vspace{0pt}
\centering
\begingroup
\ifdefined\DNquantcaptionstyle\DNquantcaptionstyle\fi
\caption{\textbf{F1 and IoU on six CD datasets.} SECOND reports class means for semantic change and pixel scores for binary change. N/A denotes unreported scores.}
\label{tab:overview-cd}
\label{tab:cmp-second}
\label{tab:cmp-rscd}
\label{tab:cmp-street}
\GridStyle
\setlength{\tabcolsep}{3.5pt}
\renewcommand{\arraystretch}{1.27}
\begin{tabular}{@{}G{\dimexpr\columnwidth-90pt-4\tabcolsep\relax}H{45pt}H{45pt}@{}}
\toprule
\rowcolor{gridheader}
\textbf{Method} & \textbf{F1} & \textbf{IoU} \\
\midrule
\multicolumn{3}{@{}l}{\DNdatasetname{LEVIR-CD}{\GridCiteFont\,\cite{chen2020levir}}} \\
AnyChange-H{\GridCiteFont\,\cite{zhou2024anychange}} & $0.230$ & \GridMissing \\
DynamicEarth{\GridCiteFont\,\cite{item11}} & $0.536$ & $0.366$ \\
DynamicEarth+APE{\GridCiteFont\,\cite{item11}} & $0.667$ & $0.500$ \\
AdaptOVCD{\GridCiteFont\,\cite{dou2026adaptovcd}} & $0.680$ & $0.515$ \\
\rowcolor{gridours}
\textbf{DiffNeuron} (Ours) & $\mathbf{0.688}$ & $\mathbf{0.524}$ \\
\noalign{\vskip 1.2pt}
\hdashline[2.4pt/1.8pt]
\noalign{\vskip 1.4pt}
\multicolumn{3}{@{}l}{\DNdatasetname{WHU-CD}{\GridCiteFont\,\cite{ji2018whu}}} \\
PCA-KM{\GridCiteFont\,\cite{item11}} & $0.102$ & $0.054$ \\
AnyChange{\GridCiteFont\,\cite{zhou2024anychange}} & $0.136$ & $0.073$ \\
DCVA{\GridCiteFont\,\cite{saha2019dcva}} & $0.196$ & $0.109$ \\
GMCD{\GridCiteFont\,\cite{item11}} & $0.197$ & $0.109$ \\
SCM{\GridCiteFont\,\cite{item11}} & $0.313$ & $0.186$ \\
DynamicEarth{\GridCiteFont\,\cite{item11}} & $0.577$ & $0.406$ \\
\rowcolor{gridours}
\textbf{DiffNeuron} (Ours) & $\mathbf{0.659}$ & $\mathbf{0.491}$ \\
\noalign{\vskip 1.2pt}
\hdashline[2.4pt/1.8pt]
\noalign{\vskip 1.4pt}
\multicolumn{3}{@{}l}{\DNdatasetname{S2Looking}{\GridCiteFont\,\cite{shen2021s2looking}}} \\
AnyChange-H{\GridCiteFont\,\cite{zhou2024anychange}} & $0.064$ & \GridMissing \\
DynamicEarth+APE{\GridCiteFont\,\cite{item11}} & $0.101$ & $0.053$ \\
APE-DINO{\GridCiteFont\,\cite{item11}} & $0.184$ & $0.101$ \\
DynamicEarth{\GridCiteFont\,\cite{item11}} & $0.385$ & $0.239$ \\
\rowcolor{gridours}
\textbf{DiffNeuron} (Ours) & $\mathbf{0.524}$ & $\mathbf{0.355}$ \\
\noalign{\vskip 1.2pt}
\hdashline[2.4pt/1.8pt]
\noalign{\vskip 1.4pt}
\multicolumn{3}{@{}l}{\DNdatasetname{SECOND}{\GridCiteFont\,\cite{yang2022second}}\enspace\textit{Semantic change}} \\
APE-DINO{\GridCiteFont\,\cite{item11}} & $0.187$ & $0.111$ \\
DynamicEarth+APE{\GridCiteFont\,\cite{item11}} & $0.201$ & $0.120$ \\
SAM2-DINOv2-SegEarth{\GridCiteFont\,\cite{zhang2026omniovcd}} & $0.353$ & $0.218$ \\
SAM-DINOv2-SegEarth{\GridCiteFont\,\cite{zhang2026omniovcd}} & $0.373$ & $0.234$ \\
DynamicEarth{\GridCiteFont\,\cite{item11}} & $0.380$ & $0.238$ \\
AdaptOVCD{\GridCiteFont\,\cite{dou2026adaptovcd}} & $0.427$ & $0.280$ \\
\rowcolor{gridours}
\textbf{DiffNeuron} (Ours) & $\mathbf{0.461}$ & $\mathbf{0.310}$ \\
\noalign{\vskip 1.5pt}
\multicolumn{3}{@{}l}{\hspace{0.7em}\textit{Binary union}} \\
AnyChange-H{\GridCiteFont\,\cite{zhou2024anychange}} & $0.418$ & \GridMissing \\
\rowcolor{gridours}
\textbf{DiffNeuron} (Ours) & $\mathbf{0.641}$ & $\mathbf{0.472}$ \\
\noalign{\vskip 1.2pt}
\hdashline[2.4pt/1.8pt]
\noalign{\vskip 1.4pt}
\multicolumn{3}{@{}l}{\DNdatasetname{TSUNAMI}{\GridCiteFont\,\cite{sakurada2015tsunami}}} \\
Dense-SIFT{\GridCiteFont\,\cite{sakurada2015tsunami}} & $0.649$ & \GridMissing \\
FC-Siam-diff{\GridCiteFont\,\cite{daudt2018fcef}} & $0.717$ & \GridMissing \\
CNN-Feat{\GridCiteFont\,\cite{sakurada2015tsunami}} & $0.724$ & \GridMissing \\
GeSCF{\GridCiteFont\,\cite{kim2025gescf}} & $0.728$ & \GridMissing \\
CDNet{\GridCiteFont\,\cite{alcantarilla2018vlcmucd}} & $0.774$ & \GridMissing \\
CosimNet{\GridCiteFont\,\cite{guo2018cosimnet}} & $0.806$ & \GridMissing \\
\rowcolor{gridours}
\textbf{DiffNeuron} (Ours) & $\mathbf{0.827}$ & $\mathbf{0.705}$ \\
\noalign{\vskip 1.2pt}
\hdashline[2.4pt/1.8pt]
\noalign{\vskip 1.4pt}
\multicolumn{3}{@{}l}{\DNdatasetname{VL-CMU-CD}{\GridCiteFont\,\cite{alcantarilla2018vlcmucd}}} \\
HPCFNet{\GridCiteFont\,\cite{lei2021hpcfnet}} & $0.752$ & \GridMissing \\
ZeroSCD{\GridCiteFont\,\cite{kannan2024zeroscd}} & $0.754$ & \GridMissing \\
GeSCF{\GridCiteFont\,\cite{kim2025gescf}} & $0.754$ & \GridMissing \\
SimSaC{\GridCiteFont\,\cite{park2022simsac}} & $0.797$ & \GridMissing \\
\rowcolor{gridours}
\textbf{DiffNeuron} (Ours) & $\mathbf{0.808}$ & $\mathbf{0.677}$ \\
\bottomrule
\end{tabular}
\endgroup
\end{minipage}\hfill%
\begin{minipage}[t]{\dimexpr(\textwidth-\columnsep)/2\relax}
\vspace{0pt}
\centering
\begingroup
\ifdefined\DNquantcaptionstyle\DNquantcaptionstyle\fi
\caption{\textbf{Anomaly detection on eight datasets.} We report pixel, frame, or beat AUROC and $\Omega$ for DCASE. Blue marks DiffNeuron and bold the best score.}
\label{tab:overview-ad}
\label{tab:cmp-ad-master}
\label{tab:cmp-industrial}
\label{tab:cmp-medical-ad}
\label{tab:cmp-other-ad}
\label{tab:cmp-video-ad}
\label{tab:cmp-audio-ad}
\label{tab:cmp-ecg-ad}
\GridStyle
\setlength{\tabcolsep}{3.5pt}
\renewcommand{\arraystretch}{1.097}
\begin{tabular}{@{}G{\dimexpr\columnwidth-66pt-2\tabcolsep\relax}H{66pt}@{}}
\toprule
\rowcolor{gridheader}
\textbf{Method} & \textbf{Score} \\
\midrule
\DNdatasetname{MVTec-AD}{\GridCiteFont\,\cite{bergmann2019mvtec}} & {\GridMetricFont Pixel AUROC} \\
WinCLIP+{\GridCiteFont\,\cite{jeong2023winclip}} & $0.952$ \\
AnomalyDINO-S{\GridCiteFont\,\cite{damm2025anomalydino}} & $0.968$ \\
SubspaceAD{\GridCiteFont\,\cite{subspacead2026}} & $0.975$ \\
\rowcolor{gridours}
\textbf{DiffNeuron} (Ours) & $\mathbf{0.978}$ \\
\noalign{\vskip 1.2pt}
\hdashline[2.4pt/1.8pt]
\noalign{\vskip 1.4pt}
\DNdatasetname{VisA}{\GridCiteFont\,\cite{zou2022visa}} & {\GridMetricFont Pixel AUROC} \\
WinCLIP{\GridCiteFont\,\cite{jeong2023winclip}} & $0.796$ \\
PatchCore{\GridCiteFont\,\cite{item82}} & $0.954$ \\
AnomalyCLIP{\GridCiteFont\,\cite{zhou2024anomalyclip}} & $0.955$ \\
AnomalyGPT{\GridCiteFont\,\cite{gu2024anomalygpt}} & $0.962$ \\
APRIL-GAN{\GridCiteFont\,\cite{chen2023aprilgan}} & $0.962$ \\
\rowcolor{gridours}
\textbf{DiffNeuron} (Ours) & $\mathbf{0.963}$ \\
\noalign{\vskip 1.2pt}
\hdashline[2.4pt/1.8pt]
\noalign{\vskip 1.4pt}
\DNdatasetname{Brain MRI}{\GridCiteFont\,\cite{bao2024bmad}} & {\GridMetricFont Pixel AUROC} \\
MKD{\GridCiteFont\,\cite{salehi2021mkd}} & $0.894$ \\
SimpleNet{\GridCiteFont\,\cite{liu2023simplenet}} & $0.948$ \\
CFA{\GridCiteFont\,\cite{lee2022cfa}} & $0.963$ \\
RD4AD{\GridCiteFont\,\cite{deng2022rd4ad}} & $0.965$ \\
PatchCore{\GridCiteFont\,\cite{item82}} & $0.970$ \\
\rowcolor{gridours}
\textbf{DiffNeuron} (Ours) & $\mathbf{0.981}$ \\
\noalign{\vskip 1.2pt}
\hdashline[2.4pt/1.8pt]
\noalign{\vskip 1.4pt}
\DNdatasetname{Liver CT}{\GridCiteFont\,\cite{bao2024bmad}} & {\GridMetricFont Pixel AUROC} \\
RD4AD{\GridCiteFont\,\cite{deng2022rd4ad}} & $0.960$ \\
MKD{\GridCiteFont\,\cite{salehi2021mkd}} & $0.961$ \\
PatchCore{\GridCiteFont\,\cite{item82}} & $0.964$ \\
CFA{\GridCiteFont\,\cite{lee2022cfa}} & $0.972$ \\
SimpleNet{\GridCiteFont\,\cite{liu2023simplenet}} & $0.975$ \\
\rowcolor{gridours}
\textbf{DiffNeuron} (Ours) & $\mathbf{0.992}$ \\
\noalign{\vskip 1.2pt}
\hdashline[2.4pt/1.8pt]
\noalign{\vskip 1.4pt}
\DNdatasetname{Retina OCT}{\GridCiteFont\,\cite{bao2024bmad}} & {\GridMetricFont Pixel AUROC} \\
SimpleNet{\GridCiteFont\,\cite{liu2023simplenet}} & $0.771$ \\
MKD{\GridCiteFont\,\cite{salehi2021mkd}} & $0.867$ \\
CFA{\GridCiteFont\,\cite{lee2022cfa}} & $0.911$ \\
PaDiM{\GridCiteFont\,\cite{defard2021padim}} & $0.914$ \\
CFLOW{\GridCiteFont\,\cite{item85}} & $0.938$ \\
UTRAD{\GridCiteFont\,\cite{chen2022utrad}} & $0.945$ \\
STFPM{\GridCiteFont\,\cite{wang2021stfpm}} & $0.947$ \\
\rowcolor{gridours}
\textbf{DiffNeuron} (Ours) & $\mathbf{0.962}$ \\
\noalign{\vskip 1.2pt}
\hdashline[2.4pt/1.8pt]
\noalign{\vskip 1.4pt}
\DNdatasetname{ShanghaiTech}{\GridCiteFont\,\cite{luo2017revisit}} & {\GridMetricFont Frame AUROC} \\
MemAE{\GridCiteFont\,\cite{gong2019memae}} & $0.712$ \\
Future Frame{\GridCiteFont\,\cite{liu2018futureframe}} & $0.728$ \\
Jigsaw{\GridCiteFont\,\cite{wang2022jigsaw}} & $0.843$ \\
AED{\GridCiteFont\,\cite{reiss2022aed}} & $0.859$ \\
\rowcolor{gridours}
\textbf{DiffNeuron} (Ours) & $\mathbf{0.944}$ \\
\noalign{\vskip 1.2pt}
\hdashline[2.4pt/1.8pt]
\noalign{\vskip 1.4pt}
\DNdatasetname{DCASE 2025}{\GridCiteFont\,\cite{nishida2025dcase}} & {\GridMetricFont $\Omega$} \\
AE (Mahalanobis){\GridCiteFont\,\cite{nishida2025dcase}} & $0.553$ \\
AE (MSE){\GridCiteFont\,\cite{nishida2025dcase}} & $0.563$ \\
\rowcolor{gridours}
\textbf{DiffNeuron} (Ours) & $\mathbf{0.564}$ \\
\noalign{\vskip 1.2pt}
\hdashline[2.4pt/1.8pt]
\noalign{\vskip 1.4pt}
\DNdatasetname{ECG5000}{\GridCiteFont\,\cite{item135}} & {\GridMetricFont Beat AUROC} \\
DiffusionAE{\GridCiteFont\,\cite{verardo2024fmmhead}} & $0.919$ \\
ECG-ADGAN{\GridCiteFont\,\cite{verardo2024fmmhead}} & $0.927$ \\
EncDecAD{\GridCiteFont\,\cite{verardo2024fmmhead}} & $0.982$ \\
VAE + similarity{\GridCiteFont\,\cite{matias2021ecgvae}} & $0.988$ \\
Transformer{\GridCiteFont\,\cite{item183}} & $0.990$ \\
\rowcolor{gridours}
\textbf{DiffNeuron} (Ours) & $\mathbf{0.991}$ \\
\bottomrule
\end{tabular}
\endgroup
\end{minipage}
\end{table*}

\begin{figure*}[t]
\centering
\includegraphics[width=\linewidth]{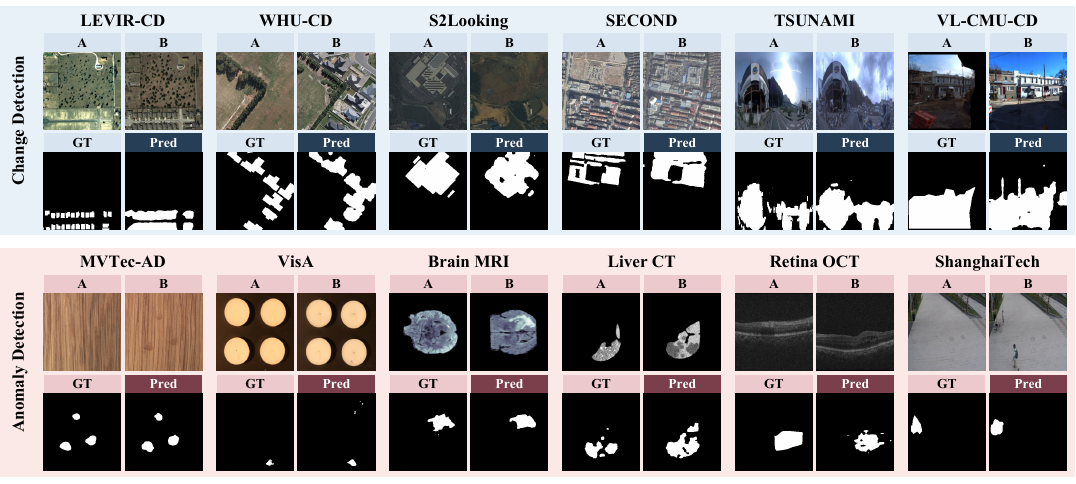}
\vspace{-0.5cm}
\caption{\textbf{DiffNeuron masks for CD (top) and AD (bottom).} A and B are reference and test inputs. GT is the annotation and Pred the DINOv3-L mask.}
\label{fig:qual}
\end{figure*}

\begin{table*}[t]
\centering
\begingroup
\DNanalysiscaptionstyle
\caption{\textbf{Effect of pretraining on pixel F1} across 12 visual datasets using identical readouts for pretrained DINOv3-L and randomly initialized DINOv3-L and ViT-L.}
\vspace{-0.3cm}
\label{tab:abl-pretraining}
\DNstyle
\DNwide
\begin{tabular}{@{}>{\raggedright\arraybackslash}p{100pt}>{\raggedleft\arraybackslash}p{66pt}>{\raggedleft\arraybackslash}p{60pt}>{\raggedleft\arraybackslash}p{62pt}>{\raggedleft\arraybackslash}p{58.7pt}>{\raggedleft\arraybackslash}p{66pt}>{\raggedleft\arraybackslash}p{74pt}@{}}
\toprule
\multicolumn{7}{@{}l}{\textbf{(a) Change Detection}} \\
\rowcolor{gridheader}
\textbf{Setting} & \textbf{LEVIR-CD}{\GridCiteFont\,\cite{chen2020levir}} & \textbf{WHU-CD}{\GridCiteFont\,\cite{ji2018whu}} & \textbf{S2Looking}{\GridCiteFont\,\cite{shen2021s2looking}} & \textbf{SECOND}{\GridCiteFont\,\cite{yang2022second}} & \textbf{TSUNAMI}{\GridCiteFont\,\cite{sakurada2015tsunami}} & \textbf{VL-CMU-CD}{\GridCiteFont\,\cite{alcantarilla2018vlcmucd}} \\
\midrule
\mbox{timm ViT-L{\GridCiteFont\,\cite{dosovitskiy2021vit}} (rand.)} & \ablval{0.181} & \ablval{0.380} & \ablval{0.131} & \ablval{0.411} & \ablval{0.703} & \ablval{0.207} \\
\mbox{DINOv3-L{\GridCiteFont\,\cite{oquab2024dinov3}} (rand.)} & \ablval{0.197} & \ablval{0.208} & \ablval{0.129} & \ablval{0.441} & \ablval{0.649} & \ablval{0.197} \\
\oursrow
\mbox{Ours \oursnote{pretrained}} & \ablval{\mathbf{0.688}} & \ablval{\mathbf{0.659}} & \ablval{\mathbf{0.524}} & \ablval{\mathbf{0.641}} & \ablval{\mathbf{0.827}} & \ablval{\mathbf{0.808}} \\
\dashmidrule
\multicolumn{7}{@{}l}{\textbf{(b) Anomaly Detection}} \\
\rowcolor{gridheader}
\textbf{Setting} & \textbf{MVTec-AD}{\GridCiteFont\,\cite{bergmann2019mvtec}} & \textbf{VisA}{\GridCiteFont\,\cite{zou2022visa}} & \textbf{Brain MRI}{\GridCiteFont\,\cite{bao2024bmad}} & \textbf{Liver CT}{\GridCiteFont\,\cite{bao2024bmad}} & \textbf{Retina OCT}{\GridCiteFont\,\cite{bao2024bmad}} & \textbf{ShanghaiTech}{\GridCiteFont\,\cite{luo2017revisit}} \\
\midrule
\mbox{DINOv3-L{\GridCiteFont\,\cite{oquab2024dinov3}} (rand.)} & \ablval{0.152} & \ablval{0.118} & \ablval{0.373} & \ablval{0.182} & \ablval{0.260} & \ablval{0.366} \\
\mbox{timm ViT-L{\GridCiteFont\,\cite{dosovitskiy2021vit}} (rand.)} & \ablval{0.162} & \ablval{0.091} & \ablval{0.378} & \ablval{0.178} & \ablval{0.261} & \ablval{0.379} \\
\oursrow
\mbox{Ours \oursnote{pretrained}} & \ablval{\mathbf{0.498}} & \ablval{\mathbf{0.257}} & \ablval{\mathbf{0.724}} & \ablval{\mathbf{0.473}} & \ablval{\mathbf{0.563}} & \ablval{\mathbf{0.638}} \\
\bottomrule
\end{tabular}

\endgroup
\end{table*}

\begin{table*}[t]
\centering
\begingroup
\DNanalysiscaptionstyle
\caption{\textbf{Neuron selection in frozen DINOv3-L.} Token AUROC uses the same $\ell_2$ readout for sparse sets of $K^*$ dimensions and the full set of $4096$ neurons.}
\label{tab:ablation}
\label{tab:abl-selection-new}
\DNstyle
\DNwide
\begin{tabular}{@{}>{\raggedright\arraybackslash}p{100pt}>{\raggedleft\arraybackslash}p{66pt}>{\raggedleft\arraybackslash}p{60pt}>{\raggedleft\arraybackslash}p{62pt}>{\raggedleft\arraybackslash}p{58.7pt}>{\raggedleft\arraybackslash}p{66pt}>{\raggedleft\arraybackslash}p{74pt}@{}}
\toprule
\multicolumn{7}{@{}l}{\textbf{(a) Change Detection}} \\
\rowcolor{gridheader}
\textbf{Selection method} & \textbf{LEVIR-CD}{\GridCiteFont\,\cite{chen2020levir}} & \textbf{WHU-CD}{\GridCiteFont\,\cite{ji2018whu}} & \textbf{S2Looking}{\GridCiteFont\,\cite{shen2021s2looking}} & \textbf{SECOND}{\GridCiteFont\,\cite{yang2022second}} & \textbf{TSUNAMI}{\GridCiteFont\,\cite{sakurada2015tsunami}} & \textbf{VL-CMU-CD}{\GridCiteFont\,\cite{alcantarilla2018vlcmucd}} \\
\midrule
\mbox{Target mean} & \ablval{0.972} & \ablval{0.740} & \ablval{0.892} & \ablval{0.832} & \ablval{0.930} & \ablval{0.916} \\
\mbox{Target--background gap} & \ablval{0.976} & \ablval{0.877} & \ablval{0.920} & \ablval{0.845} & \ablval{0.941} & \ablval{0.936} \\
\mbox{Unsigned DS} & \ablval{\mathbf{0.978}} & \ablval{0.884} & \ablval{\mathbf{0.929}} & \ablval{\mathbf{0.847}} & \ablval{0.889} & \ablval{0.940} \\
\dashmidrule
\mbox{Energy} & \ablval{0.934} & \ablval{0.584} & \ablval{0.816} & \ablval{0.825} & \ablval{0.776} & \ablval{0.878} \\
\mbox{Variance} & \ablval{0.945} & \ablval{0.592} & \ablval{0.834} & \ablval{0.827} & \ablval{0.813} & \ablval{0.879} \\
\mbox{PCA{\GridCiteFont\,}} & \ablval{0.941} & \ablval{0.596} & \ablval{0.844} & \ablval{0.816} & \ablval{0.817} & \ablval{0.886} \\
\dashmidrule
\mbox{Random} & \ablval{0.862} & \ablval{0.730} & \ablval{0.859} & \ablval{0.761} & \ablval{0.844} & \ablval{0.886} \\
\mbox{Variance-matched} & \ablval{0.915} & \ablval{0.628} & \ablval{0.807} & \ablval{0.792} & \ablval{0.635} & \ablval{0.863} \\
\mbox{Full readout} & \ablval{0.926} & \ablval{0.590} & \ablval{0.847} & \ablval{0.811} & \ablval{0.848} & \ablval{0.891} \\
\dashmidrule
\oursrow
\mbox{Ours} & \ablval{\mathbf{0.978}} & \ablval{\mathbf{0.912}} & \ablval{\mathbf{0.929}} & \ablval{\mathbf{0.847}} & \ablval{\mathbf{0.944}} & \ablval{\mathbf{0.946}} \\
\dashmidrule
\multicolumn{7}{@{}l}{\textbf{(b) Anomaly Detection}} \\
\rowcolor{gridheader}
\textbf{Selection method} & \textbf{MVTec-AD}{\GridCiteFont\,\cite{bergmann2019mvtec}} & \textbf{VisA}{\GridCiteFont\,\cite{zou2022visa}} & \textbf{Brain MRI}{\GridCiteFont\,\cite{bao2024bmad}} & \textbf{Liver CT}{\GridCiteFont\,\cite{bao2024bmad}} & \textbf{Retina OCT}{\GridCiteFont\,\cite{bao2024bmad}} & \textbf{ShanghaiTech}{\GridCiteFont\,\cite{luo2017revisit}} \\
\midrule
\mbox{Target mean} & \ablval{0.878} & \ablval{0.881} & \ablval{0.895} & \ablval{0.929} & \ablval{0.823} & \ablval{0.965} \\
\mbox{Target--background gap} & \ablval{0.899} & \ablval{0.903} & \ablval{0.918} & \ablval{0.942} & \ablval{0.846} & \ablval{0.966} \\
\mbox{Unsigned DS} & \ablval{0.907} & \ablval{0.928} & \ablval{0.696} & \ablval{0.648} & \ablval{0.765} & \ablval{\mathbf{0.969}} \\
\dashmidrule
\mbox{Energy} & \ablval{0.839} & \ablval{0.747} & \ablval{0.832} & \ablval{0.662} & \ablval{0.721} & \ablval{0.960} \\
\mbox{Variance} & \ablval{0.837} & \ablval{0.790} & \ablval{0.832} & \ablval{0.702} & \ablval{0.740} & \ablval{0.962} \\
\mbox{PCA{\GridCiteFont\,}} & \ablval{0.829} & \ablval{0.837} & \ablval{0.855} & \ablval{0.801} & \ablval{0.758} & \ablval{0.961} \\
\dashmidrule
\mbox{Random} & \ablval{0.836} & \ablval{0.825} & \ablval{0.871} & \ablval{0.875} & \ablval{0.805} & \ablval{0.963} \\
\mbox{Variance-matched} & \ablval{0.817} & \ablval{0.865} & \ablval{0.853} & \ablval{0.881} & \ablval{0.815} & \ablval{0.954} \\
\mbox{Full readout} & \ablval{0.846} & \ablval{0.855} & \ablval{0.869} & \ablval{0.836} & \ablval{0.786} & \ablval{0.963} \\
\dashmidrule
\oursrow
\mbox{Ours} & \ablval{\mathbf{0.909}} & \ablval{\mathbf{0.938}} & \ablval{\mathbf{0.953}} & \ablval{\mathbf{0.977}} & \ablval{\mathbf{0.948}} & \ablval{\mathbf{0.969}} \\
\bottomrule
\end{tabular}

\endgroup
\end{table*}

\subsection{Experimental Settings}
\label{sec:exp-impl}

\noindent\textbf{Datasets.}
Our evaluation covers six CD and eight AD datasets spanning eight subdomains and four input modalities (\cref{fig:evaluation-scope}). The CD datasets comprise LEVIR-CD~\cite{chen2020levir}, WHU-CD~\cite{ji2018whu}, S2Looking~\cite{shen2021s2looking}, SECOND~\cite{yang2022second}, TSUNAMI~\cite{sakurada2015tsunami}, and VL-CMU-CD~\cite{alcantarilla2018vlcmucd}. LEVIR-CD and S2Looking images are divided into four non-overlapping tiles. For LEVIR-CD, WHU-CD, S2Looking, SECOND, and VL-CMU-CD, calibration uses the released training or validation partition, while evaluation uses the full official test set. Their calibration pools contain $64$, $126$, $200$, $150$, and $150$ image pairs, respectively, and each resample (random seed) draws half of the corresponding pool. The fixed test sets contain $128$, $690$, $1000$, $1694$, and $429$ pairs, respectively. TSUNAMI has no official split, so each resample divides its image pairs equally into disjoint calibration and evaluation subsets.
The AD datasets comprise MVTec-AD~\cite{bergmann2019mvtec}, VisA~\cite{zou2022visa}, the Brain MRI, Liver CT, and Retina OCT subsets of BMAD~\cite{bao2024bmad}, ShanghaiTech~\cite{luo2017revisit}, DCASE 2025 Task~2~\cite{nishida2025dcase}, and ECG5000~\cite{item135}. Morlet scalograms~\cite{torrence1998wavelet,arts2022fcwt} are used to represent audio recordings and ECG signals. Except for the industrial comparison in \cref{sec:exp-comparison}, each AD resample splits the data into stratified $40\%$ calibration and $60\%$ evaluation subsets. Pair and clip identities are grouped during splitting to prevent related tiles or frames from crossing the calibration/evaluation boundary.
CD uses the historical observation as the reference. The industrial comparison in \cref{sec:exp-comparison} uses the mean representation of normal training images as the reference and calibrates each category with four labeled anomalous images. These images come from a random $40\%$ calibration split of each category's test set, and evaluation uses only the remaining $60\%$. Other industrial and medical experiments use a normal image from the same category, and ShanghaiTech uses a normal frame from the same clip. Audio and ECG use the mean of up to $256$ normal training samples. Each backbone uses one operating layer across all datasets, while the neuron set and detection threshold are calibrated for each dataset and fixed during testing.

\looseness=-1
\noindent\textbf{Metrics.}
Dense detection is evaluated using token-level or pixel-level AUROC~\cite{fawcett2006roc}, F1 score~\cite{vanrijsbergen1979information}, and intersection over union (IoU)~\cite{everingham2010voc}, as specified for each experiment. Pixel scores are bilinearly upsampled to a $256{\times}256$ evaluation grid, and ground-truth masks are reduced to the same grid by taking the maximum within each image block. We report frame-level AUROC for ShanghaiTech~\cite{luo2017revisit} and beat-level AUROC for ECG5000~\cite{item135}. For DCASE~\cite{nishida2025dcase}, we report the overall score $\Omega$ across machine types. Overall DCASE AUROC is the arithmetic mean across machine types.
Each resample redraws the calibration subset or calibration/evaluation split according to the dataset protocol. Published scores are quoted as reported and include training-free, normal-only, and supervised methods.

\looseness=-1
\noindent\textbf{Hyperparameters.}
We evaluate DINOv3-L~\cite{oquab2024dinov3}, DINOv2-L~\cite{item1}, and CLIP-L~\cite{radford2021clip} with all weights frozen. Comparisons with prior methods use DINOv3-L; the DINOv2-L and CLIP-L results are provided in the supplementary material. Dense inputs use resolutions of $512$ for DINOv3-L and $448$ for DINOv2-L and CLIP-L, yielding a $32{\times}32$ token grid. Sample-level inputs use resolution $224$. Native neurons are read after the MLP activation and before the down projection, yielding $4096$ neurons per block. Feature extraction runs on one NVIDIA RTX~A6000 GPU.
Layer localization examines the latter half of each backbone, averages the nine strongest channel selectivity scores ($m=9$), and selects the deepest layer within $2\%$ of the maximum ($\delta_\ell=0.02$). The operating layers are 24, 24, and 19 for DINOv3-L, DINOv2-L, and CLIP-L, respectively, with layers numbered from 1. Differential selectivity uses $\epsilon=10^{-6}$. The candidate neuron budgets are $\{1,2,4,8,16,24,32,48,64,96,128,192,256\}$, extended by $\{512,1024,2048,4096\}$. In \cref{eq:sparse-set}, we set $\delta_K=0.005$ for dense prediction and $\delta_K=0$ for audio and ECG, where $K^*$ maximizes calibration sample AUROC.
Detection scores use the $\ell_2$ distance over selected neurons without per-neuron normalization. Image and frame scores use the maximum spatial token response, while audio and ECG scores use the $q=0.9$ token-response quantile. A global threshold maximizes calibration F1 over 80 score quantiles in $[0.5,0.999]$ for dense prediction. For audio and ECG, AUROC and $\Omega$ are computed from continuous scores without thresholding.

\subsection{Comparison with State-of-the-Art Methods}
\label{sec:exp-comparison}

\Cref{tab:overview-cd,tab:overview-ad} compare DiffNeuron with published methods on six CD and eight AD datasets.
DiffNeuron uses labeled calibration examples with a frozen DINOv3-L backbone.
Within this backbone, the operating layer is fixed across datasets, and calibration selects the neurons used in each dataset's $\ell_2$ readout.
For CD, F1 and IoU measure agreement between the thresholded change mask and the annotation.
For AD, continuous scores rank pixels, frames, recordings, or heartbeats by their deviation from a normal reference.
We report baseline scores under their published protocols, which differ in the amount and type of supervision (\cref{sec:exp-impl}).

\begin{figure*}[t]
\centering
\includegraphics[width=\linewidth]{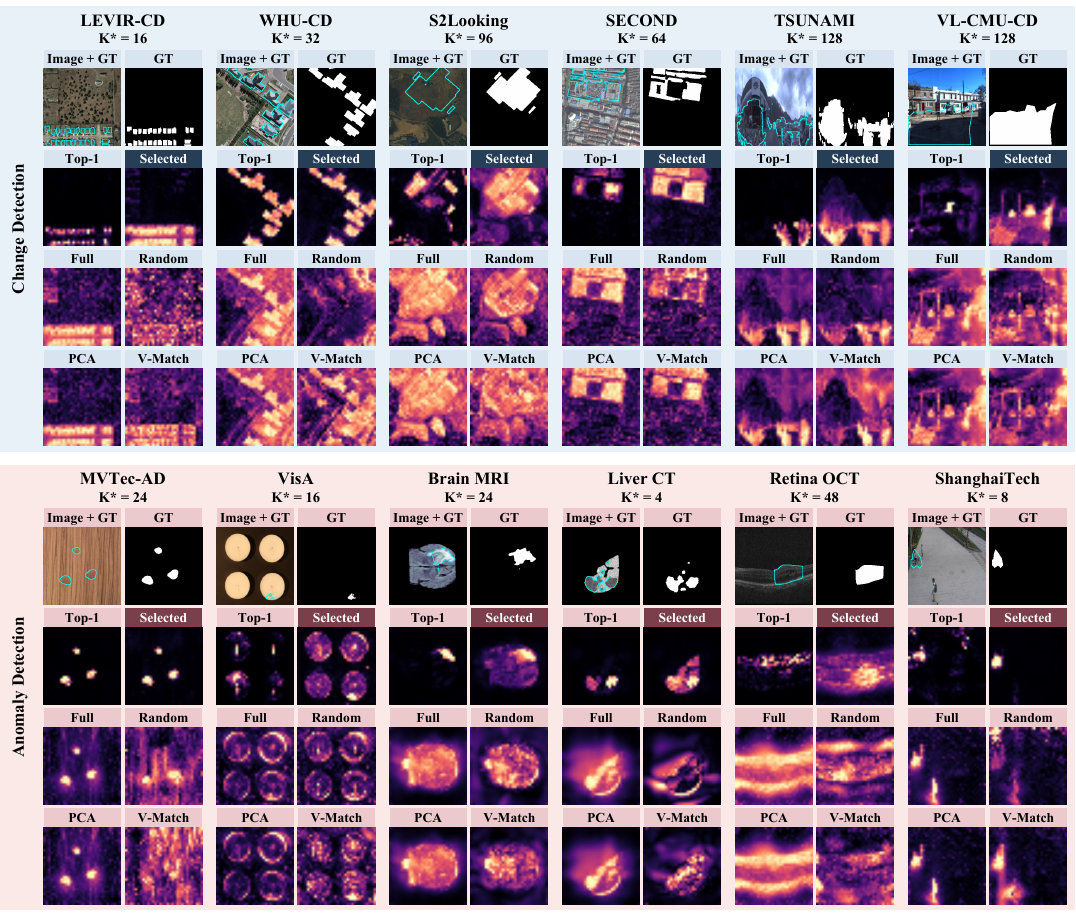}
\caption{\textbf{DINOv3-L responses for CD (top) and AD (bottom).} Each map spans its 1st to 99th percentile. V-Match denotes the subset matched by variance.}
\label{fig:specificity-maps}
\vspace{-0.3cm}
\end{figure*}

\noindent\textbf{Change Detection.}
On S2Looking, DiffNeuron reaches $0.524$ pixel F1 and $0.355$ IoU, compared with $0.385$ and $0.239$ for DynamicEarth~\cite{item11} (\cref{tab:overview-cd}).
Against the same baseline on WHU-CD, DiffNeuron gains $0.082$ in pixel F1 and $0.085$ in IoU.
The F1 margin is narrower on LEVIR-CD, where DiffNeuron scores $0.688$ and the closest listed baseline scores $0.680$.
On SECOND, calibrating separate neuron sets and thresholds for six semantic classes yields $0.461$ macro F1, above the $0.427$ of AdaptOVCD~\cite{dou2026adaptovcd}.
Each class contributes equally to this macro score, regardless of how many changed pixels it contains.
A single readout calibrated on the union of the six masks gives $0.641$ binary F1 and $0.472$ IoU.
In street scenes, DiffNeuron reaches $0.827$ F1 on TSUNAMI, above CosimNet~\cite{guo2018cosimnet} and GeSCF~\cite{kim2025gescf}, and $0.808$ on VL-CMU-CD, above SimSaC~\cite{park2022simsac} and ZeroSCD~\cite{kannan2024zeroscd}.
With only F1 available for the street-scene baselines, DiffNeuron leads by $0.021$ on TSUNAMI and $0.011$ on VL-CMU-CD.

\begin{figure*}[t]
\centering
\includegraphics[width=0.97\linewidth]{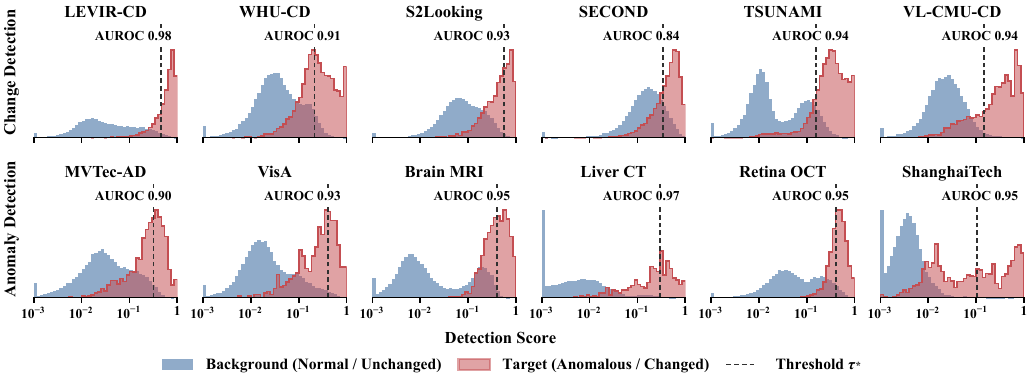}
\vspace{-0.4cm}
\caption{\textbf{Normalized scores for CD (top) and AD (bottom).} Red marks targets and blue background. Dashes mark thresholds. AUROC uses raw scores.}
\label{fig:score-separability}
\vspace{-0.3cm}
\end{figure*}

\begin{figure*}[t]
\centering
\includegraphics[width=0.97\linewidth]{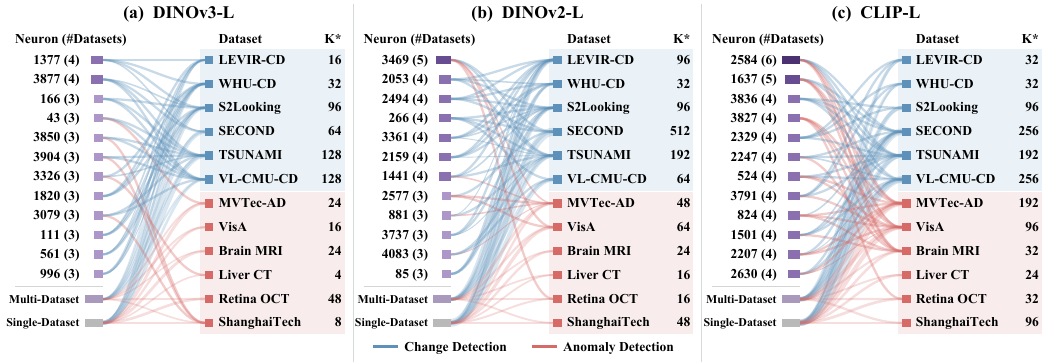}
\vspace{-0.4cm}
\caption{\textbf{Stable neuron selection across datasets.} Edges link neurons to CD (blue) or AD (red) datasets in at least eight of ten resamples. Width gives frequency, parentheses give dataset counts, and $K^*$ is the displayed budget. Multi-Dataset groups neurons linked to multiple datasets and Single-Dataset those linked to one. Unlike the 13 shared neurons, listed neurons need not be linked to both CD and AD datasets.}
\label{fig:abl-jaccard}
\vspace{-0.4cm}
\end{figure*}

\looseness=-1
\noindent\textbf{Anomaly Detection.}
With four labeled anomalous images per industrial category, DiffNeuron reaches $0.978$ pixel AUROC on MVTec-AD and $0.963$ on VisA (\cref{tab:overview-ad}).
These images are drawn from a $40\%$ calibration split of each category's test set, and evaluation uses the remaining $60\%$.
SubspaceAD~\cite{subspacead2026} reports $0.975$ on MVTec-AD, and AnomalyGPT~\cite{gu2024anomalygpt} reports $0.962$ on VisA.
Across three medical datasets, pixel AUROC ranges from $0.962$ on Retina OCT to $0.992$ on Liver CT.
The closest listed baselines are STFPM~\cite{wang2021stfpm} on Retina OCT ($0.947$) and SimpleNet~\cite{liu2023simplenet} on Liver CT ($0.975$).
On Brain MRI, DiffNeuron reaches $0.981$, compared with $0.970$ for PatchCore~\cite{item82}.
For ShanghaiTech video, the maximum token score in each frame gives $0.944$ frame AUROC, compared with $0.859$ for AED~\cite{reiss2022aed}.
This pooling rule allows an anomaly confined to a small region to determine the score for the entire frame.
For audio and ECG, DiffNeuron scores Morlet scalograms.
Each recording or heartbeat receives one continuous score, the $0.9$ quantile of its token responses relative to a normal reference.
On DCASE 2025, DiffNeuron reaches $\Omega=0.564$ using a stratified $40\%$ calibration and $60\%$ evaluation split.
The published autoencoder~\cite{nishida2025dcase} reports $0.563$ with mean squared error on the challenge split, which limits direct comparison.
On ECG5000, the same image encoder achieves $0.991$ beat AUROC, compared with $0.990$ for the published Transformer~\cite{item183}.

\noindent\textbf{Qualitative Localization Results.}
\label{sec:exp-qualitative}
\Cref{fig:qual} shows where the thresholded readout agrees with the annotations and where it loses detail.
On LEVIR-CD, it identifies the changed rows of buildings but merges some neighboring footprints.
The S2Looking prediction covers the main changed structure but leaves small holes inside the annotated footprint.
In the VL-CMU-CD street scene, several narrow predicted regions extend above the annotated boundary.
On MVTec-AD, the readout locates all three marked defects as distinct regions.
It also localizes the annotated targets in Brain MRI and ShanghaiTech without a domain-specific decoder or mask refinement.
The Retina OCT prediction overlaps the marked region but includes isolated foreground pixels outside its contour.
The pixel AUROCs in \cref{tab:overview-ad} measure how well scores rank anomalous pixels, while the masks show how precisely a fixed threshold delineates each region.

\subsection{Sparse Readout of Latent Differential Knowledge}
\label{sec:exp-ablation}
We use ten calibration resamples to examine three properties of the readout. Randomly initialized backbones test the contribution of pretraining, alternative rankings test neuron selection, and response maps and token scores test spatial specificity.

\noindent\textbf{Dependence on Pretraining.}
We apply the same labeled calibration and readout procedure to pretrained DINOv3-L~\cite{oquab2024dinov3}, randomly initialized DINOv3-L, and a randomly initialized timm ViT-L~\cite{dosovitskiy2021vit} (\cref{tab:abl-pretraining}).
All three backbones remain frozen, so the two DINOv3-L settings compare different weights in the same architecture.
Across 12 visual datasets, mean pixel F1 is $0.608$ for pretrained DINOv3-L, $0.273$ for random DINOv3-L, and $0.289$ for random timm ViT-L.
Pretrained DINOv3-L outperforms both controls on every dataset.
On WHU-CD, it reaches $0.659$, compared with $0.208$ and $0.380$ for the random controls.
The same pattern holds on Brain MRI, where the three scores are $0.724$, $0.373$, and $0.378$.
With identical supervision for neuron selection, the pretrained representations yield a stronger readout for both changed and anomalous regions.

\noindent\textbf{Sparse Readout and Selection Controls.}
At one frozen DINOv3-L layer, the $\ell_2$ readout compares the $K^*$ neurons ranked by DS with all $4096$ neurons (\cref{tab:abl-selection-new}).
Selection raises token AUROC on all 12 visual datasets, from $0.590$ to $0.912$ on WHU-CD and from $0.786$ to $0.948$ on Retina OCT.
With budgets and splits matched, supervised controls use the target mean, the gap between target and background means, or the magnitude of DS in \cref{eq:neuron-selection}.
Discarding the sign lowers Liver CT AUROC from $0.977$ to $0.648$ and leaves ShanghaiTech unchanged.
Other controls rank units by mean response or variance, draw random subsets, or match each selected unit to a distinct unselected unit with the closest variance.
PCA fits centered responses and scores the norm after projecting uncentered responses.
DS exceeds these five controls on every dataset.

\begin{table}[t]
\centering
\begingroup
\DNanalysiscaptionstyle
\caption{\textbf{DINOv3-L spatial specificity.} Ratio gives target/background contrast relative to all units. Gain is the token AUROC increase over unselected units.}
\label{tab:specificity}
\vspace{-0.2cm}
\DNstyle
\newcommand{\gaincell}[1]{{\leavevmode\color{teal}$+#1$}}
\setlength{\tabcolsep}{1pt}
\begin{tabular}{@{}>{\raggedright\arraybackslash}p{68.3pt}>{\raggedleft\arraybackslash}p{21.4pt}>{\raggedleft\arraybackslash}p{29.3pt}@{\hspace{6pt}}>{\raggedright\arraybackslash}p{68pt}>{\raggedleft\arraybackslash}p{22.7pt}>{\raggedleft\arraybackslash}p{\dimexpr\linewidth-223.7pt\relax}@{}}
\toprule
\multicolumn{6}{c}{DINOv3-L{\GridCiteFont\,\cite{oquab2024dinov3}}} \\
\dashmidrule
\multicolumn{3}{c}{(a) Change Detection} & \multicolumn{3}{c}{(b) Anomaly Detection} \\
\rowcolor{gridheader}
\textbf{Dataset} & \textbf{Ratio} & \textbf{Gain} & \textbf{Dataset} & \textbf{Ratio} & \textbf{Gain} \\
\midrule
LEVIR-CD{\GridCiteFont\,\cite{chen2020levir}} & $6.20$ & \gaincell{0.085} & MVTec-AD{\GridCiteFont\,\cite{bergmann2019mvtec}} & $2.60$ & \gaincell{0.082} \\
WHU-CD{\GridCiteFont\,\cite{ji2018whu}} & $4.06$ & \gaincell{0.340} & VisA{\GridCiteFont\,\cite{zou2022visa}} & $3.25$ & \gaincell{0.086} \\
S2Looking{\GridCiteFont\,\cite{shen2021s2looking}} & $2.64$ & \gaincell{0.109} & Brain MRI{\GridCiteFont\,\cite{bao2024bmad}} & $3.49$ & \gaincell{0.092} \\
SECOND{\GridCiteFont\,\cite{yang2022second}} & $1.53$ & \gaincell{0.062} & Liver CT{\GridCiteFont\,\cite{bao2024bmad}} & $11.86$ & \gaincell{0.152} \\
TSUNAMI{\GridCiteFont\,\cite{sakurada2015tsunami}} & $4.23$ & \gaincell{0.168} & Retina OCT{\GridCiteFont\,\cite{bao2024bmad}} & $3.07$ & \gaincell{0.168} \\
VL-CMU-CD{\GridCiteFont\,\cite{alcantarilla2018vlcmucd}} & $7.77$ & \gaincell{0.083} & ShanghaiTech{\GridCiteFont\,\cite{luo2017revisit}} & $15.45$ & \gaincell{0.017} \\
\bottomrule
\end{tabular}
\endgroup
\end{table}

\noindent\textbf{Spatial Specificity.}
\label{sec:exp-deeper}
We divide the mean target response by the mean background response and normalize this contrast by the same ratio for all neurons (\cref{tab:specificity}).
Selection increases contrast on every visual dataset, from $1.53{\times}$ on SECOND to $15.45{\times}$ on ShanghaiTech.
The token AUROC comparison uses unselected neurons as its baseline.
Selected neurons rank targets better on all 12 datasets, with a gain of $0.017$ on ShanghaiTech and $0.340$ on WHU-CD.
The largest increase in mean contrast therefore need not give the largest improvement in token ranking.
In the Liver CT example in \cref{fig:specificity-maps}, the selected set covers more of the annotated region than the top neuron alone, while the full readout also responds outside it.
Each map is scaled separately to show the spatial extent of its responses.

\noindent\textbf{Target and Background Score Separation.}
\Cref{fig:score-separability} plots target and background token scores for one calibration resample.
Target tokens belong to changed regions in CD and anomalous regions in AD.
On LEVIR-CD and Liver CT, target scores concentrate near the upper end of the plotted range, with token AUROCs of $0.98$ and $0.97$.
The distributions overlap more on SECOND, where AUROC is $0.84$ and moving the threshold trades missed targets against false positives.
The dashed line marks the threshold chosen during calibration to produce a binary mask.
On ShanghaiTech, token AUROC reaches $0.95$ even though some target tokens fall below this threshold and are missed in the mask.
The histograms use normalized scores for display, while AUROC evaluates the ranking of the original continuous scores across thresholds.

\subsection{Cross-Task Sharing and Transfer}
\label{sec:exp-sharing}

\label{sec:application}

\noindent\textbf{Selection Stability and Cross-Task Recurrence.}
For each dataset, we count how often a neuron is selected across ten calibration resamples (\cref{fig:abl-jaccard}).
Selection in at least eight resamples establishes a stable association with that dataset.
To qualify as shared across tasks, the neuron must meet this threshold on at least one CD dataset and one AD dataset.
A stable link to one dataset indicates repeatability, and links to several CD datasets establish recurrence within the CD family.
In block~24 of DINOv3-L, 13 of the $4096$ neurons meet the criterion for cross-task sharing.
Neuron~43 recurs on TSUNAMI and VL-CMU-CD, which compare street scenes over time, and on MVTec-AD, which compares industrial images with a normal reference.
The same native neuron is thus selected under two different definitions of a target region.

\begin{table}[t]
\centering
\begingroup
\DNanalysiscaptionstyle
\caption{\textbf{AUROC of five shared neurons} versus the mean of 30 random sets of five.}
\vspace{-0.2cm}
\label{tab:shared-topk}
\DNstyle
\setlength{\tabcolsep}{1pt}
\begin{tabular}{@{}>{\raggedright\arraybackslash}p{67.5pt}>{\columncolor{oursblue}\raggedleft\arraybackslash}p{28pt}>{\raggedleft\arraybackslash}p{24pt}@{\hspace{6pt}}>{\raggedright\arraybackslash}p{67.5pt}>{\columncolor{oursblue}\raggedleft\arraybackslash}p{28pt}>{\raggedleft\arraybackslash}p{\dimexpr\linewidth-229pt\relax}@{}}
\toprule
\multicolumn{3}{c}{(a) Change Detection} & \multicolumn{3}{c}{(b) Anomaly Detection} \\
\rowcolor{gridheader}
\textbf{Dataset} & \textbf{Shared} & \textbf{Rand.} & \textbf{Dataset} & \textbf{Shared} & \textbf{Rand.} \\
\midrule
LEVIR-CD{\GridCiteFont\,\cite{chen2020levir}} & $\mathbf{0.809}$ & $0.673$ & MVTec-AD{\GridCiteFont\,\cite{bergmann2019mvtec}} & $\mathbf{0.836}$ & $0.720$ \\
WHU-CD{\GridCiteFont\,\cite{ji2018whu}} & $\mathbf{0.827}$ & $0.621$ & VisA{\GridCiteFont\,\cite{zou2022visa}} & $\mathbf{0.889}$ & $0.764$ \\
S2Looking{\GridCiteFont\,\cite{shen2021s2looking}} & $\mathbf{0.796}$ & $0.679$ & Brain MRI{\GridCiteFont\,\cite{bao2024bmad}} & $\mathbf{0.854}$ & $0.747$ \\
SECOND{\GridCiteFont\,\cite{yang2022second}} & $0.564$ & $\mathbf{0.643}$ & Liver CT{\GridCiteFont\,\cite{bao2024bmad}} & $\mathbf{0.845}$ & $0.717$ \\
TSUNAMI{\GridCiteFont\,\cite{sakurada2015tsunami}} & $\mathbf{0.876}$ & $0.646$ & Retina OCT{\GridCiteFont\,\cite{bao2024bmad}} & $\mathbf{0.853}$ & $0.699$ \\
VL-CMU-CD{\GridCiteFont\,\cite{alcantarilla2018vlcmucd}} & $\mathbf{0.837}$ & $0.755$ & ShanghaiTech{\GridCiteFont\,\cite{luo2017revisit}} & $\mathbf{0.806}$ & $0.688$ \\
\bottomrule
\end{tabular}
\vspace{-0.4cm}
\endgroup
\end{table}

\noindent\textbf{Reuse of Shared Neurons.}
We fix one set of five shared neurons across all 12 source datasets (\cref{tab:shared-topk}).
For each neuron, we sum its selection frequencies within CD and within AD and rank it by the smaller sum, giving priority to recurrence in both families.
Ties are resolved by total frequency and then mean within-dataset rank.
All 12 datasets contribute to the ranking and are evaluated again with the fixed set.
The five highest-ranked neurons average $0.816$ AUROC, compared with $0.696$ for 30 random sets of five.
The shared set exceeds the random mean on 11 datasets, with its largest gain on TSUNAMI ($0.876$ versus $0.646$).
SECOND is the exception, with $0.564$ for the shared set and $0.643$ for the random sets.
The manipulation experiment below tests transfer to datasets excluded from neuron selection.

\begin{table}[t]
\centering
\begingroup
\DNanalysiscaptionstyle
\caption{\textbf{Manipulation localization with 13 shared neurons.} Pixel AUROC uses the fixed set on both datasets. Random scores average $20{,}000$ equally sized subsets.}
\vspace{-0.2cm}
\label{tab:application-iml}
\DNstyle
\begin{tabular}{@{}>{\raggedright\arraybackslash}p{100.945pt}>{\raggedleft\arraybackslash}p{70pt}>{\raggedleft\arraybackslash}p{70pt}@{}}
\toprule
\rowcolor{gridheader}
\textbf{Method} & \textbf{CASIA v1}{\GridCiteFont\,\cite{dong2013casia}} & \textbf{AutoSplice}{\GridCiteFont\,\cite{jia2023autosplice}} \\
\midrule
NOI1{\GridCiteFont\,\cite{mahdian2009noise}} & $0.586$ & \GridMissing \\
DiffusionIML{\GridCiteFont\,\cite{zhang2025diffusioniml}} & $0.587$ & \GridMissing \\
\multicolumn{3}{@{}l}{{\color{black!65}\itshape Readout}} \\
Random subset & $0.551$ & $0.552$ \\
Full readout & $0.644$ & $0.670$ \\
\oursrow CD--AD shared neurons
& $\mathbf{0.675}$
& $\mathbf{0.695}$ \\
\bottomrule
\end{tabular}
\vspace{-0.4cm}
\endgroup
\end{table}

\looseness=-1
\noindent\textbf{Transfer to Image Manipulation Localization.}
We apply all 13 shared DINOv3-L neurons to $920$ manipulated images from CASIA v1~\cite{dong2013casia} and $3621$ from AutoSplice JPEG-100~\cite{jia2023autosplice}.
The set is fixed before either dataset is evaluated, so manipulation labels play no role in neuron selection.
Each input is a single image whose mean token activation serves as its reference.
We score each token by its $\ell_2$ distance from that mean on the 13 fixed coordinates and upsample the resulting map (\cref{eq:readout,eq:task-score}).
Pixel AUROC is $0.675$ on CASIA v1 and $0.695$ on AutoSplice, compared with $0.644$ and $0.670$ for the full readout (\cref{tab:application-iml}).
Averaging over $20{,}000$ random sets of 13 gives $0.551$ and $0.552$.
The shared set therefore retains information for localizing manipulations even when the test image supplies its own reference.

\begin{table}[t]
\centering
\begingroup
\DNanalysiscaptionstyle
\caption{\textbf{Mean AUROC on six CD and eight AD datasets.} Baselines read all units in ResNet and VMamba or the detection heads in YOLO and RT-DETR.}
\vspace{-0.2cm}
\label{tab:crossarchitecture}
\label{tab:detector-transfer}
\DNstyle
\begin{tabular}{@{}>{\raggedright\arraybackslash}p{92.945pt}>{\raggedleft\arraybackslash}p{34pt}>{\raggedleft\arraybackslash}p{34pt}>{\columncolor{oursblue}\raggedleft\arraybackslash}p{34pt}>{\columncolor{oursblue}\raggedleft\arraybackslash}p{34pt}@{}}
\toprule
\rowcolor{gridheader}
\textbf{Model} & \multicolumn{2}{c}{\textbf{Baseline}} & \multicolumn{2}{c}{\textbf{+ DiffNeuron}} \\
\cmidrule(lr){2-3}\cmidrule(lr){4-5}
\rowcolor{gridheader}
 & \textbf{CD} & \textbf{AD} & \textbf{CD} & \textbf{AD} \\
\midrule
ResNet-50{\GridCiteFont\,\cite{he2016resnet}}
& $0.726$ & $0.814$ & $\mathbf{0.812}$ & $\mathbf{0.874}$ \\
VMamba-T{\GridCiteFont\,\cite{liu2024vmamba}}
& $0.757$ & $0.831$ & $\mathbf{0.862}$ & $\mathbf{0.896}$ \\
\dashmidrule
YOLO11n{\GridCiteFont\,\cite{jocher2024yolo11}}
& $0.610$ & $0.731$ & $\mathbf{0.866}$ & $\mathbf{0.878}$ \\
YOLO11s{\GridCiteFont\,\cite{jocher2024yolo11}}
& $0.620$ & $0.751$ & $\mathbf{0.880}$ & $\mathbf{0.889}$ \\
YOLO11m{\GridCiteFont\,\cite{jocher2024yolo11}}
& $0.605$ & $0.777$ & $\mathbf{0.886}$ & $\mathbf{0.906}$ \\
\dashmidrule
RT-DETRv2-S{\GridCiteFont\,\cite{lv2024rtdetrv2}}
& $0.660$ & $0.717$ & $\mathbf{0.858}$ & $\mathbf{0.856}$ \\
RT-DETRv2-M{\GridCiteFont\,\cite{lv2024rtdetrv2}}
& $0.651$ & $0.754$ & $\mathbf{0.825}$ & $\mathbf{0.888}$ \\
RT-DETRv2-L{\GridCiteFont\,\cite{lv2024rtdetrv2}}
& $0.663$ & $0.761$ & $\mathbf{0.826}$ & $\mathbf{0.895}$ \\
\bottomrule
\end{tabular}
\vspace{-0.4cm}
\endgroup
\end{table}

\subsection{Generalization across Pretrained Models}
\looseness=-1
\noindent\textbf{Vision Foundation Models.}
We apply the same DS ranking and $\ell_2$ readout to the native MLP neurons of DINOv3-L~\cite{oquab2024dinov3}, DINOv2-L~\cite{item1}, and CLIP-L~\cite{radford2021clip} (\cref{fig:abl-jaccard}).
All three encoders expose $4096$ neurons per block.
Layer localization selects block~24 in both DINO models and block~19 in CLIP-L, and each operating layer stays fixed across datasets.
On LEVIR-CD, the displayed calibration resample selects 16, 96, and 32 neurons, respectively.
All three encoders select 32 neurons on WHU-CD, whereas the corresponding budgets on SECOND are 64, 512, and 256.
Agreement in budget on WHU-CD concerns the number of units retained, since each encoder defines its own neuron coordinates.
Each panel includes neurons that recur on several datasets and others associated with a single dataset.
The common procedure thus accommodates different budgets and neuron identities in each pretrained representation.

\begin{figure}[t]
\centering
\includegraphics[width=0.98\linewidth]{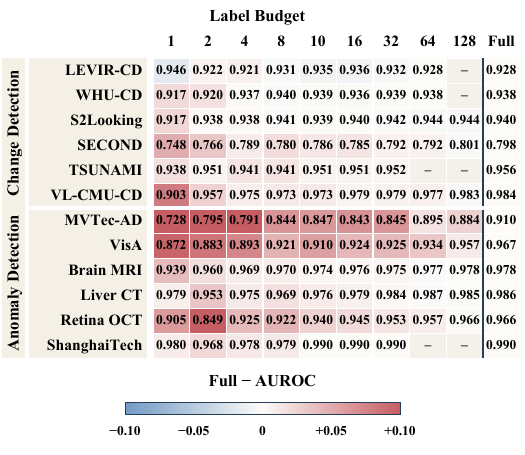}
\vspace{-0.2cm}
\caption{\textbf{DINOv3-L test pixel AUROC by label budget.} Color gives the gap to full calibration after reselection. Dashes mark unavailable budgets.}
\label{fig:label-efficiency}
\end{figure}

\noindent\textbf{Convolutional and State-Space Backbones.}
We apply DS ranking and the Euclidean readout to hidden convolutional channels in ResNet-50~\cite{he2016resnet} and MLP neurons in VMamba-T~\cite{liu2024vmamba} (\cref{tab:crossarchitecture}).
Eight independent LEVIR-CD validation pairs ($32$ tiles) determine one operating layer per backbone.
We keep that layer fixed across six CD and eight AD datasets and compare the selected units with all units at the same location.
In ResNet-50, mean AUROC rises from $0.726$ to $0.812$ for CD and from $0.814$ to $0.874$ for AD.
In VMamba-T, the corresponding changes are $0.757$ to $0.862$ and $0.831$ to $0.896$.
Both backbones show a larger gain on CD than on AD.
Because the weights and operating layer are fixed within each comparison, these gains measure the effect of restricting the distance calculation to the selected units.

\looseness=-1
\noindent\textbf{Pretrained Object Detectors.}
We evaluate six frozen COCO-pretrained~\cite{lin2014coco} detectors, YOLO11n/s/m~\cite{jocher2024yolo11} and RT-DETRv2-S/M/L~\cite{lv2024rtdetrv2}, on the same dataset pools over ten calibration resamples (\cref{tab:detector-transfer}).
For the baseline, we rasterize predicted boxes with their class confidence scores and compare the maps for the reference and observation.
DiffNeuron selects a spatial layer and its channels by DS, then scores differences between the internal responses at each location.
The internal maps cover locations even when the final head assigns them no box.
The selected readout yields higher mean CD and AD AUROC than the detection heads in all six detectors.
For YOLO11m, CD AUROC rises from $0.605$ to $0.886$ and AD AUROC from $0.777$ to $0.906$.
Within the RT-DETRv2 family, the S model has the strongest CD readout ($0.858$), while the L model has the strongest AD readout ($0.895$).

\subsection{Further Analysis}
\label{sec:exp-deeper-analysis}

\looseness=-1
\noindent\textbf{Calibration Label Budget.}
At each label budget, we draw examples from the entire calibration pool, recompute the neuron ranking and $K^*$, and hold the backbone and test data fixed (\cref{fig:label-efficiency}).
For each dataset, we subtract the AUROC at the specified budget from the full-pool AUROC before taking the median within each task.
With one labeled example, the median test pixel AUROC gap to full calibration is $0.022$ for CD and $0.050$ for AD.
On LEVIR-CD, however, one example yields a higher test AUROC than the full pool ($0.946$ versus $0.928$).
With four examples, the median gaps shrink to $0.008$ and $0.027$.
At this budget, Brain MRI reaches $0.969$, within $0.009$ of its full-pool score.
MVTec-AD still trails its own full-pool score by $0.119$ with the same number of labels.
At 32 examples, the median gaps reach $0.002$ for CD and $0.008$ for AD.
The median CD gap is smaller at each of these budgets, although the number of labels needed to approach full calibration varies across datasets.

\begin{figure}[t]
\centering
\includegraphics[width=0.98\linewidth]{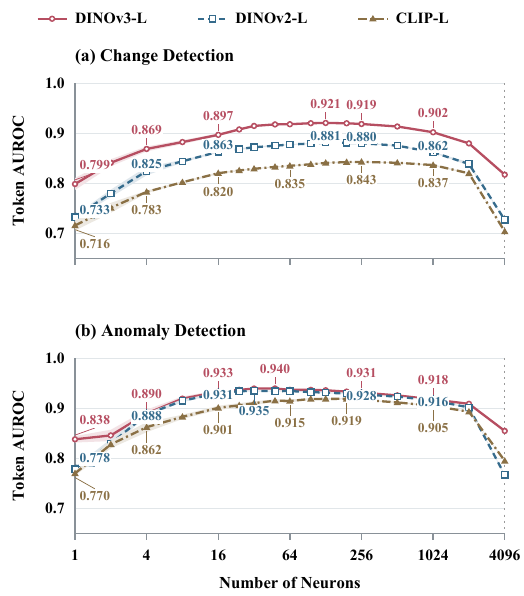}
\vspace{-0.2cm}
\caption{\textbf{Token AUROC by neuron budget for CD and AD.} Bands show one standard deviation over ten resamples. The log scale ends at $K=4096$.}
\vspace{-0.3cm}
\label{fig:neuron-budget}
\end{figure}

\noindent\textbf{Neuron Budget.}
\Cref{fig:neuron-budget} varies the number of DS-ranked neurons while fixing the $\ell_2$ readout over ten calibration resamples.
Each larger set retains the previously selected neurons and adds units with lower DS scores.
In each of the 36 visual dataset and backbone combinations, at least one subset achieves higher mean test token AUROC than all $4096$ neurons.
For DINOv3-L, mean CD AUROC reaches $0.921$ with 128 neurons and mean visual AD AUROC reaches $0.940$ with 48.
These budgets retain about $3.1\%$ and $1.2\%$ of the neurons in the operating layer, respectively.
For DINOv2-L and CLIP-L, mean AUROC on both tasks also falls as the budget grows from $1024$ to $4096$ neurons.
Adding coordinates can only increase or preserve a token's $\ell_2$ norm, yet AUROC can fall if the added units raise background scores more than target scores.
These test curves characterize sensitivity to budget.
For dense prediction, $K^*$ is the smallest budget that achieves at least $99.5\%$ of the best calibration AUROC.

\begin{table}[t]
\centering
\begingroup
\DNanalysiscaptionstyle
\caption{\textbf{DINOv3-L readouts} from the last one, three, or five blocks at fixed $K^*$.}
\vspace{-0.2cm}
\label{tab:abl-multilayer}
\DNstyle
\begin{tabular}{@{}>{\raggedright\arraybackslash}p{72.945pt}>{\columncolor{oursblue}\centering\arraybackslash}p{54pt}>{\centering\arraybackslash}p{54pt}>{\centering\arraybackslash}p{54pt}@{}}
\toprule
\rowcolor{gridheader}
\textbf{Dataset} & \textbf{1 block} & \textbf{3 blocks} & \textbf{5 blocks} \\
\midrule
\multicolumn{4}{@{}l}{{\color{black!65}\itshape Change Detection --- Pixel F1}} \\
\mbox{LEVIR-CD{\GridCiteFont\,\cite{chen2020levir}}} & \ablval{0.688} & \ablval{0.725} & \ablval{\mathbf{0.728}} \\
\mbox{WHU-CD{\GridCiteFont\,\cite{ji2018whu}}} & \ablval{\mathbf{0.659}} & \ablval{0.643} & \ablval{0.635} \\
\mbox{S2Looking{\GridCiteFont\,\cite{shen2021s2looking}}} & \ablval{\mathbf{0.524}} & \ablval{0.476} & \ablval{0.471} \\
\mbox{SECOND{\GridCiteFont\,\cite{yang2022second}}} & \ablval{\mathbf{0.641}} & \ablval{0.628} & \ablval{0.626} \\
\mbox{TSUNAMI{\GridCiteFont\,\cite{sakurada2015tsunami}}} & \ablval{\mathbf{0.827}} & \ablval{0.764} & \ablval{0.742} \\
\mbox{VL-CMU-CD{\GridCiteFont\,\cite{alcantarilla2018vlcmucd}}} & \ablval{\mathbf{0.808}} & \ablval{0.805} & \ablval{0.802} \\
\dashmidrule
\multicolumn{4}{@{}l}{{\color{black!65}\itshape Anomaly Detection --- Pixel F1}} \\
\mbox{MVTec-AD{\GridCiteFont\,\cite{bergmann2019mvtec}}} & \ablval{0.498} & \ablval{\mathbf{0.513}} & \ablval{0.457} \\
\mbox{VisA{\GridCiteFont\,\cite{zou2022visa}}} & \ablval{\mathbf{0.257}} & \ablval{0.199} & \ablval{0.204} \\
\mbox{Brain MRI{\GridCiteFont\,\cite{bao2024bmad}}} & \ablval{\mathbf{0.724}} & \ablval{0.607} & \ablval{0.695} \\
\mbox{Liver CT{\GridCiteFont\,\cite{bao2024bmad}}} & \ablval{0.473} & \ablval{\mathbf{0.519}} & \ablval{0.517} \\
\mbox{Retina OCT{\GridCiteFont\,\cite{bao2024bmad}}} & \ablval{\mathbf{0.563}} & \ablval{0.519} & \ablval{0.462} \\
\mbox{ShanghaiTech{\GridCiteFont\,\cite{luo2017revisit}}} & \ablval{0.638} & \ablval{\mathbf{0.717}} & \ablval{0.708} \\
\dashmidrule
\multicolumn{4}{@{}l}{{\color{black!65}\itshape Audio --- $\Omega$}} \\
\mbox{DCASE 2025{\GridCiteFont\,\cite{nishida2025dcase}}} & \ablval{\mathbf{0.564}} & \ablval{0.552} & \ablval{0.541} \\
\dashmidrule
\multicolumn{4}{@{}l}{{\color{black!65}\itshape ECG --- Beat AUROC}} \\
\mbox{ECG5000{\GridCiteFont\,\cite{item135}}} & \ablval{0.991} & \ablval{\mathbf{0.992}} & \ablval{0.990} \\
\bottomrule
\end{tabular}
\vspace{-0.3cm}
\endgroup
\end{table}

\looseness=1
\noindent\textbf{Readout Depth and Distance.}
At a fixed budget $K^*$, we jointly rank neurons from the last one, three, or five DINOv3-L blocks and apply the same $\ell_2$ readout without learned fusion (\cref{tab:abl-multilayer}).
Selecting a neuron from an additional block therefore changes the composition of the readout while keeping its width fixed.
Relative to one block, three and five blocks lower pixel F1 on eight and nine of the 12 visual datasets, respectively.
F1 falls from $0.827$ to $0.764$ and $0.742$ on TSUNAMI but rises from $0.688$ to $0.725$ and $0.728$ on LEVIR-CD.
On MVTec-AD, three blocks raise F1 from $0.498$ to $0.513$, but five lower it to $0.457$.
The largest gap between $\ell_1$ and $\ell_2$ is $0.009$ on Brain MRI, and $\ell_\infty$ gives lower AUROC than $\ell_2$ on all 12 datasets.
On SECOND, for example, token AUROC is $0.847$ with $\ell_2$ and $0.816$ with $\ell_\infty$.
At each token, $\ell_1$ and $\ell_2$ pool differences across neurons, while $\ell_\infty$ takes the largest magnitude.

\begin{figure}[t]
\centering
\includegraphics[width=0.95\linewidth]{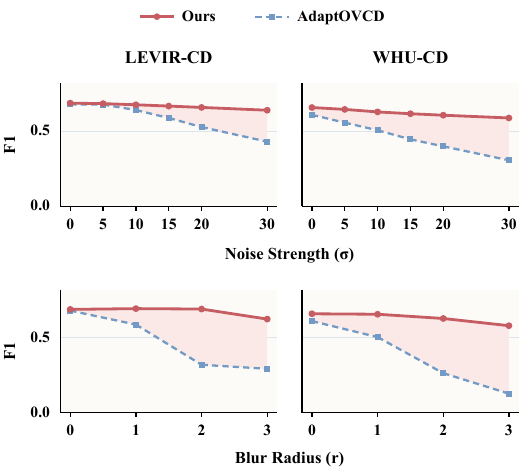}
\vspace{-0.4cm}
\caption{\textbf{Pixel F1 under noise (top) and blur (bottom).} Both inputs are corrupted (noise $\sigma$ on a 0 to 255 scale). Shading gives the gap to AdaptOVCD.}
\vspace{-0.3cm}
\label{fig:robust-curves}
\end{figure}

\begin{figure}[t]
\centering
\includegraphics[width=0.95\linewidth]{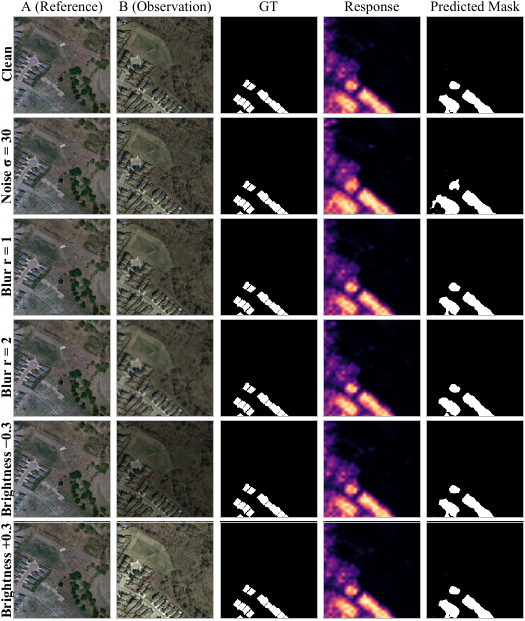}
\vspace{-0.2cm}
\caption{\textbf{S2Looking maps and masks} with only observation B corrupted.}
\label{fig:corruption-map}
\end{figure}

\looseness=-1
\noindent\textbf{Robustness to Input Corruptions.}
We fix the neurons and threshold selected on clean data and corrupt both observations in LEVIR-CD and WHU-CD (\cref{fig:robust-curves}).
We vary Gaussian noise up to $\sigma=30$ on the 0 to 255 intensity scale and blur up to radius $r=3$.
On LEVIR-CD, DiffNeuron and AdaptOVCD~\cite{dou2026adaptovcd} start at nearly the same clean F1, and the gap widens as either corruption strengthens.
At the strongest tested levels, DiffNeuron's pixel F1 drops by $0.047$ to $0.070$ under Gaussian noise and by $0.065$ to $0.079$ under blur, with larger losses for AdaptOVCD.
On both datasets, DiffNeuron's F1 advantage at $r=3$ exceeds its advantage at $\sigma=30$.
\Cref{fig:corruption-map} shows an S2Looking pair with only observation B corrupted.
The reference and the ground-truth mask are identical across rows, so the maps show how changes in the appearance of B affect localization.
Under noise, blur, and brightness shifts, the response remains concentrated on the same changed structures, although adjacent regions merge in the predicted masks.

\looseness=-1
\noindent\textbf{Inference Cost.}
Once activations are available, gathering neurons, scoring tokens, upsampling, and thresholding together take less than $0.2\,\mathrm{ms}$.
On one RTX A6000 at batch size one, median online time is $120.9\,\mathrm{ms}$ for CD when both observations are encoded and $60.2\,\mathrm{ms}$ for AD with cached references (\cref{tab:abl-cost}).
Even for the shorter AD path, the isolated readout takes less than $0.34\%$ of the median online time.
CD takes $60.7\,\mathrm{ms}$ longer than cached AD, consistent with the additional backbone pass for the reference image.
For context, AnomalyDINO~\cite{damm2025anomalydino} takes $256.2\,\mathrm{ms}$ on MVTec-AD, and the SAM-H~\cite{kirillov2023sam} automatic mask generator (AMG) takes $1718.0\,\mathrm{ms}$ on LEVIR-CD for proposal generation alone.
On MVTec-AD, DiffNeuron thus takes about $23.5\%$ of AnomalyDINO's median inference time.
Times omit preprocessing, calibration, and reference setup.
When AD uses a fixed normal prototype, its activations are computed once and reused for subsequent observations.

\begin{table}[tb]
\centering
\begingroup
\DNanalysiscaptionstyle
\caption{\textbf{Median latency on one RTX A6000 (batch size 1).} CD encodes pairs. AD caches references. Times omit preprocessing, calibration, and reference setup. AMG denotes automatic mask generator.}
\label{tab:abl-cost}
\DNstyle
\begin{tabular}{>{\raggedright\arraybackslash}p{\dimexpr\linewidth-4\tabcolsep-46pt\relax}>{\raggedleft\arraybackslash}p{46pt}}
\toprule
\rowcolor{gridheader}
\textbf{Method} & \textbf{Time (ms) $\downarrow$} \\
\midrule
\multicolumn{2}{@{}l}{\emph{Change Detection}: LEVIR-CD{\GridCiteFont\,\cite{chen2020levir}}} \\
\oursrow Ours \oursnote{DINOv3-L} & $\mathbf{120.9}$ \\
SAM-H AMG (proposals){\GridCiteFont\,\cite{kirillov2023sam}} & $1718.0$ \\
\multicolumn{2}{@{}l}{\emph{Anomaly Detection}: MVTec-AD{\GridCiteFont\,\cite{bergmann2019mvtec}}} \\
\oursrow Ours \oursnote{DINOv3-L} & $\mathbf{60.2}$ \\
AnomalyDINO{\GridCiteFont\,\cite{damm2025anomalydino}} & $256.2$ \\
\bottomrule
\end{tabular}

\endgroup
\end{table}

\section{Conclusion}
\label{sec:conclusion}
DiffNeuron uses labeled calibration examples to identify native neurons in a frozen vision model whose activation differences distinguish anomalous or changed regions from the background.
At each token, it measures the Euclidean distance between the responses of these neurons to the reference and the observation.
On all 12 visual datasets, this sparse readout yields higher token AUROC than the full readout from the same DINOv3-L layer.
The selected sets vary across datasets, with 13 neurons recurring in both anomaly and change detection.
Without reselection, these neurons localize manipulated regions on CASIA v1 and AutoSplice with higher pixel AUROC than the full readout and the mean of equally sized random subsets.
These neurons remain informative even when the test image supplies its own reference, providing evidence for a shared component of latent differential knowledge in pretrained vision models.

\def\IEEEbibitemsep{0.7pt plus .5pt}
\bibliographystyle{IEEEtran}
\bibliography{ref}

\appendices
\crefalias{section}{appendix}
\crefalias{subsection}{appendix}
\setcounter{equation}{0}
\renewcommand{\theequation}{A\arabic{equation}}
\renewcommand{\theHequation}{A\arabic{equation}}
\setcounter{table}{0}
\renewcommand{\thetable}{A\arabic{table}}
\renewcommand{\theHtable}{A\arabic{table}}
\section{Separation Guarantees for the Sparse Readout}
\label{app:theory}

This appendix relates the selection quantities of DiffNeuron (Section~3.2 of the main paper) to the AUROC of its readout.
It contains six parts.
\Cref{app:setting} fixes the notation on a labeled pool.
\Cref{app:bound} bounds the AUROC of any score from both sides by the gap between its class means and the sum of its class variances (\cref{thm:auroc}).
\Cref{app:neuron} applies this bound to a single neuron and explains the sign and the normalization of DS (\cref{lem:ds,cor:neuron}).
\Cref{app:sets} turns to neuron sets.
The gap of the squared response is additive over neurons, and the DS of the squared response is a weighted mean over a partition of the set, which states when the sparse readout is more selective than the full readout (\cref{prop:sets,lem:mediant,prop:sparse-full}).
\Cref{app:budget} derives a criterion for enlarging a neuron set and shows how the guarantee saturates as the neuron budget grows (\cref{cor:budget,prop:equal}).
\Cref{app:scope} states the scope of these results.
\Cref{tab:notation} lists the notation.
Equations numbered (A1), (A2), \ldots{} belong to this appendix, and Eq.~($n$), Section~$n$, and Table~$n$ without a prefix refer to the main paper.
All statements hold exactly on a finite labeled pool and assume no data distribution.

\begin{table*}[!t]
\centering
\caption{\textbf{Notation.} The last column of each half gives the defining equation or location. Symbols used inside a single proof are defined there.}
\label{tab:notation}
\footnotesize
\setlength{\tabcolsep}{4pt}
\renewcommand{\arraystretch}{1.12}
\begin{tabular}{@{}l>{\raggedright\arraybackslash}p{168.9pt}l@{\hspace{1.5em}}l>{\raggedright\arraybackslash}p{168.9pt}l@{}}
\toprule
Symbol & Meaning & Def. & Symbol & Meaning & Def.\\
\midrule
\multicolumn{3}{@{}l@{\hspace{1.5em}}}{\itshape Main paper} & \multicolumn{3}{@{}l@{}}{\itshape This appendix (continued)}\\
$N,\ i$ & Pairs in a pool; pair index & Sec.~3.2 & $c^{\pm}(\xi,\zeta)$ & Class covariances & \eqref{eq:class-cov}\\
$P,\ p$ & Tokens per input; token index & Sec.~3.2 & $\omega^{\pm}(\xi)$ & Class variances, $c^{\pm}(\xi,\xi)$ & \ref{app:setting}\\
$R\in\{A,B\}$ & Reference and observation sides & Sec.~3.2 & $\gamma(\xi),\ \omega(\xi)$ & Gap and spread & \eqref{eq:gap-spread}\\
$\mathcal D_{\mathrm{cal}}$ & Calibration pool of a dataset & Sec.~3.2 & $\nu(\xi)$ & Mean level, $\mu^{+}(\xi)+\mu^{-}(\xi)$ & \eqref{eq:ds-exact}\\
$\ell^{*}$ & Operating layer & (4) & $\DSbar(\xi),\ \bar\omega(\xi)$ & Exact DS; normalized spread & \eqref{eq:ds-exact}\\
$U,\ u$ & Native neurons at $\ell^{*}$; neuron index & Sec.~3.2 & $A(\xi)$ & AUROC in rank form & \eqref{eq:auroc-rank}\\
$H_{R,i,u}(p)$ & Activation of neuron $u$ at token $p$ & (5) & $\kappa(z)$ & Pair score; a tie counts one half & \eqref{eq:kappa}\\
$\Delta^{\mathrm{neu}}_{i,u}(p)$ & $|H_{B,i,u}(p)-H_{A,i,u}(p)|$; pooled as $\Delta^{\mathrm{neu}}_u$ & Sec.~3.2 & $r_{\mathcal N,i}(p),\ r_{\mathcal N}$ & Response of a neuron set $\mathcal N$ & \eqref{eq:set-response}\\
$M_i(p)$ & Target label of token $p$ in pair $i$ & Sec.~3.2 & $A(\mathcal N)$ & AUROC of $r_{\mathcal N}$ & \ref{app:setting}\\
$X$ & Absolute differences of a unit & Sec.~3.2 & $\mathcal N_{\mathrm{full}},\ \mathcal N^{*c}$ & All $U$ neurons; complement of $\mathcal N^{*}$ & \ref{app:setting}\\
$\Delta^{+},\ \Delta^{-}$ & Target and background means & (1), (2) & $h$ & Strictly increasing transform & Thm.~\ref{thm:auroc}\\
$\epsilon$ & Guard against division by zero & (1) & $Y$ & Pair difference of a score & Thm.~\ref{thm:auroc}\\
$\mathrm{DS}(X;M)$ & Differential selectivity & (3) & $Y_{\mathcal N}$ & Pair difference of $r_{\mathcal N}^{2}$ & Prop.~\ref{prop:sets}\\
$S_u$ & DS of neuron $u$ & (6) & $\alpha$ & Positive scaling constant & Lem.~\ref{lem:ds}\\
$K,\ \mathcal K$ & Neuron budget; candidate budgets & Sec.~3.2 & $\bar S_u,\ \bar\omega_u$ & Exact DS, normalized spread of $u$ & Cor.~\ref{cor:neuron}\\
$\mathcal N_K$ & The $K$ highest-ranked neurons & Sec.~3.2 & $\gamma_{\mathcal N},\ \omega_{\mathcal N}$ & Gap and spread of $r_{\mathcal N}^{2}$ & \ref{app:sets}\\
$K^{*},\ \mathcal N^{*}$ & Selected budget and neuron set & (7) & $\DSbar_{\mathcal N},\ \bar\omega_{\mathcal N}$ & Exact DS, normalized spread of $r_{\mathcal N}^{2}$ & \ref{app:sets}\\
$\delta_K$ & Budget tolerance & (7) & $\gamma_u$ & Gap of $r_{\{u\}}^{2}$ & \ref{app:sets}\\
$A_{\mathrm{cal}}(K)$ & Calibration AUROC of $\mathcal N_K$ & Sec.~3.2 & $\beta(\mathcal N)$ & AUROC lower bound of a set & \eqref{eq:beta}\\
$r_{K,i}(p)$ & Token response of $\mathcal N_K$ & (8) & $\mathcal C$ & Neuron set added to $\mathcal N$ & Prop.~\ref{prop:sets}\\
$\mathbf g_i(p)$ & Activation difference over all $U$ neurons & (12) & $\chi_{\mathcal N,\mathcal C}$ & Summed class covariance of $r_{\mathcal N}^{2}$, $r_{\mathcal C}^{2}$ & \eqref{eq:chi}\\
\multicolumn{3}{@{}l@{\hspace{1.5em}}}{\itshape This appendix} & $w_j$ & Weights over a partition & \eqref{eq:mediant}\\
$\mathcal E^{\pm},\ n^{\pm}$ & Target and background entries; their sizes & \eqref{eq:entries} & $\lambda$ & Weight of $\mathcal N^{*}$ in the full readout & Prop.~\ref{prop:sparse-full}\\
$\xi,\ \zeta$ & Entry scores & \ref{app:setting} & $\bar\gamma,\ \sigma_{\pm}^{2},\ \rho$ & Equal gap, variances, and correlation & Prop.~\ref{prop:equal}\\
$\mu^{\pm}(\xi)$ & Class means & \eqref{eq:class-mean} & $\sigma^{2}$ & $\sigma_{+}^{2}+\sigma_{-}^{2}$ & Prop.~\ref{prop:equal}\\
\bottomrule
\end{tabular}
\end{table*}

\subsection{Setting}
\label{app:setting}

All quantities are taken at layer $\ell^{*}$ on one labeled pool of $N$ pairs, as in Section~3.2.
An entry is a pair--token index $(i,p)$.
The target and background entries form the sets
\begin{equation}
\mathcal E^{+}=\{(i,p):M_i(p)=1\},\qquad
\mathcal E^{-}=\{(i,p):M_i(p)=0\},
\label{eq:entries}
\end{equation}
with sizes $n^{+}$ and $n^{-}$.
We assume $n^{+}\geq1$ and $n^{-}\geq1$.

An entry score $\xi=[\xi_i(p)]_{i,p}$ assigns a real value to every entry.
Its class means and class covariances with another score $\zeta$ are
\begin{align}
\mu^{\pm}(\xi)&=\frac{1}{n^{\pm}}\sum_{(i,p)\in\mathcal E^{\pm}}\xi_i(p),
\label{eq:class-mean}\\
c^{\pm}(\xi,\zeta)&=\frac{1}{n^{\pm}}\sum_{(i,p)\in\mathcal E^{\pm}}
\tilde\xi^{\pm}_i(p)\,\tilde\zeta^{\pm}_i(p),
\label{eq:class-cov}
\end{align}
where $\tilde\xi^{\pm}_i(p)=\xi_i(p)-\mu^{\pm}(\xi)$ centers the score within its class.
The class variances are $\omega^{\pm}(\xi)=c^{\pm}(\xi,\xi)$.
We call
\begin{equation}
\gamma(\xi)=\mu^{+}(\xi)-\mu^{-}(\xi),\qquad
\omega(\xi)=\omega^{+}(\xi)+\omega^{-}(\xi)
\label{eq:gap-spread}
\end{equation}
the gap and the spread of $\xi$.
For a nonnegative score with $\mu^{+}(\xi)+\mu^{-}(\xi)>0$, the mean level, the exact DS, and the normalized spread are
\begin{equation}
\nu(\xi)=\mu^{+}(\xi)+\mu^{-}(\xi),\quad
\DSbar(\xi)=\frac{\gamma(\xi)}{\nu(\xi)},\quad
\bar\omega(\xi)=\frac{\omega(\xi)}{\nu(\xi)^{2}}.
\label{eq:ds-exact}
\end{equation}
The quantity $\DSbar(\xi)$ is the DS of Eq.~(3) computed from the exact class means.
For a unit with differences $X\geq0$, Eqs.~(1) and (2) read
\begin{equation}
\Delta^{+}(X;M)=\frac{n^{+}\mu^{+}(X)}{n^{+}+\epsilon},\qquad
\Delta^{-}(X;M)=\frac{n^{-}\mu^{-}(X)}{n^{-}+\epsilon}.
\label{eq:delta-class}
\end{equation}
The means $\Delta^{+}$ and $\Delta^{-}$ therefore equal the class means up to the factor introduced by $\epsilon$.

The AUROC of $\xi$ in rank form~\cite{hanley1982roc,fawcett2006roc} is
\begin{equation}
A(\xi)=\frac{1}{n^{+}n^{-}}\sum_{(i,p)\in\mathcal E^{+}}\ \sum_{(i',p')\in\mathcal E^{-}}
\kappa\bigl(\xi_i(p)-\xi_{i'}(p')\bigr),
\label{eq:auroc-rank}
\end{equation}
where
\begin{equation}
\kappa(z)=\mathbb I[z>0]+\tfrac12\,\mathbb I[z=0].
\label{eq:kappa}
\end{equation}
It is the fraction of target--background pairs that $\xi$ orders correctly, with ties counted as one half, which is the Mann--Whitney statistic divided by $n^{+}n^{-}$~\cite{mann1947test,bamber1975area}.

For a neuron set $\mathcal N\subseteq\{1,\ldots,U\}$, the response of entry $(i,p)$ is
\begin{equation}
\begin{aligned}
r_{\mathcal N,i}(p)
&=\bigl\|\mathbf H_{B,i,\mathcal N}(p)-\mathbf H_{A,i,\mathcal N}(p)\bigr\|_2\\
&=\Bigl(\sum_{u\in\mathcal N}\Delta^{\mathrm{neu}}_{i,u}(p)^{2}\Bigr)^{1/2},
\end{aligned}
\label{eq:set-response}
\end{equation}
as in Eq.~(8), and $r_{\mathcal N}=[r_{\mathcal N,i}(p)]_{i,p}$ collects it over the pool.
We write $A(\mathcal N)=A(r_{\mathcal N})$.
For $\mathcal N=\mathcal N_K$ on $\mathcal D_{\mathrm{cal}}$, the response is $r_{K,i}(p)$, and $A(\mathcal N_K)$ is the token-level $A_{\mathrm{cal}}(K)$ of the visual datasets.
For $\mathcal N=\{u\}$, the response is $\Delta^{\mathrm{neu}}_{i,u}(p)$.
The full set is $\mathcal N_{\mathrm{full}}=\{1,\ldots,U\}$, whose response is $\|\mathbf g_i(p)\|_2$ in the notation of Eq.~(12).

\subsection{A Two-Sided AUROC Bound}
\label{app:bound}

\begin{theorem}[Gap and spread bound the AUROC]
\label{thm:auroc}
Let $\xi$ be an entry score with gap $\gamma=\gamma(\xi)$ and spread $\omega=\omega(\xi)$.

(i) If $\gamma>0$, then
\begin{equation}
A(\xi)\geq\frac{\gamma^{2}}{\gamma^{2}+\omega}.
\label{eq:auroc-lower}
\end{equation}

(ii) If $\gamma<0$, then
\begin{equation}
A(\xi)\leq\frac{\omega}{\gamma^{2}+\omega}.
\label{eq:auroc-upper}
\end{equation}

(iii) If $h$ is strictly increasing on the range of $\xi$, then $A(h\circ\xi)=A(\xi)$, where $h\circ\xi=[h(\xi_i(p))]_{i,p}$.
\end{theorem}

\begin{IEEEproof}
Draw a target entry $(i,p)$ uniformly from $\mathcal E^{+}$ and a background entry $(i',p')$ uniformly from $\mathcal E^{-}$, independently of each other.
Let $Y=\xi_i(p)-\xi_{i'}(p')$.
Then $\mathbb E[Y]=\gamma$, independence gives $\operatorname{Var}(Y)=\omega$, and by \cref{eq:auroc-rank,eq:kappa},
\begin{equation}
A(\xi)=\mathbb P(Y>0)+\tfrac12\,\mathbb P(Y=0).
\label{eq:auroc-prob}
\end{equation}

For (i), let $\gamma>0$ and fix any $a\geq0$.
The event $Y\leq0$ implies $\gamma-Y+a\geq\gamma+a>0$.
Markov's inequality~\cite{boucheron2013concentration} applied to $(\gamma-Y+a)^{2}$ then gives
\begin{equation}
\mathbb P(Y\leq0)\leq\frac{\mathbb E\bigl[(\gamma-Y+a)^{2}\bigr]}{(\gamma+a)^{2}}
=\frac{\omega+a^{2}}{(\gamma+a)^{2}}.
\label{eq:markov}
\end{equation}
The choice $a=\omega/\gamma$ minimizes the right-hand side and yields
\begin{equation}
\mathbb P(Y\leq0)\leq\frac{\omega}{\gamma^{2}+\omega},
\label{eq:cantelli}
\end{equation}
which is Cantelli's one-sided Chebyshev inequality~\cite{cantelli1928confini}.
Hence $A(\xi)\geq\mathbb P(Y>0)=1-\mathbb P(Y\leq0)\geq\gamma^{2}/(\gamma^{2}+\omega)$.

For (ii), $\kappa(-z)=1-\kappa(z)$ by \cref{eq:kappa}, so
\begin{equation}
A(-\xi)=1-A(\xi).
\label{eq:auroc-flip}
\end{equation}
The score $-\xi$ has gap $-\gamma>0$ and spread $\omega$.
Part (i) gives $1-A(\xi)\geq\gamma^{2}/(\gamma^{2}+\omega)$, which is \cref{eq:auroc-upper}.

For (iii), a strictly increasing $h$ preserves the sign of every difference $\xi_i(p)-\xi_{i'}(p')$.
Each term of \cref{eq:auroc-rank} is therefore unchanged.
\end{IEEEproof}

The bound depends on the score only through the ratio $\gamma^{2}/\omega$, which is Fisher's two-class criterion for a scalar score~\cite{fisher1936use}.
It cannot be improved from the gap and the spread alone.
Consider a constant background score and a target score with two values, one of them just below the background value.
As this value approaches the background value, the right-hand side of \cref{eq:auroc-lower} converges to $A(\xi)$.
Part (iii) allows the bound to be evaluated on any increasing transform of a response.
We use the response itself for a single neuron and the squared response for a neuron set.

\subsection{Differential Selectivity of a Single Neuron}
\label{app:neuron}

\begin{lemma}[Properties of DS]
\label{lem:ds}
Let $X\geq0$ collect the differences of a unit.
Write $\Delta^{+}=\Delta^{+}(X;M)$, $\Delta^{-}=\Delta^{-}(X;M)$, and $\mathrm{DS}=\mathrm{DS}(X;M)$ as in Eq.~(3).

(i) $-1<\mathrm{DS}<1$.

(ii) $\mathrm{DS}$ has the sign of $\Delta^{+}-\Delta^{-}$.

(iii) For every constant $\alpha>0$,
\begin{equation}
\begin{aligned}
&\mathrm{DS}(\alpha X;M)-\mathrm{DS}(X;M)\\
&\quad=\mathrm{DS}(X;M)\,\frac{\epsilon\,(\alpha-1)}{\alpha\,(\Delta^{+}+\Delta^{-})+\epsilon}.
\end{aligned}
\label{eq:ds-scale}
\end{equation}

(iv) If $\nu(X)>0$, then
\begin{equation}
\bigl|\mathrm{DS}(X;M)-\DSbar(X)\bigr|
\leq\epsilon\Bigl(\frac12+\frac{1+\epsilon}{\nu(X)}\Bigr).
\label{eq:ds-eps}
\end{equation}
\end{lemma}

\begin{IEEEproof}
Both $\Delta^{+}$ and $\Delta^{-}$ are nonnegative because $X\geq0$ and $M_i(p)\in\{0,1\}$.
Hence $|\Delta^{+}-\Delta^{-}|\leq\Delta^{+}+\Delta^{-}<\Delta^{+}+\Delta^{-}+\epsilon$, which gives (i).
The denominator of Eq.~(3) is positive, which gives (ii).

For (iii), Eqs.~(1) and (2) are linear in $X$, so $\Delta^{\pm}(\alpha X;M)=\alpha\,\Delta^{\pm}$.
With $w=\Delta^{+}+\Delta^{-}$,
\begin{equation}
\frac{\alpha\,(\Delta^{+}-\Delta^{-})}{\alpha\,w+\epsilon}-\frac{\Delta^{+}-\Delta^{-}}{w+\epsilon}
=\frac{(\Delta^{+}-\Delta^{-})\,\epsilon\,(\alpha-1)}{(\alpha\,w+\epsilon)(w+\epsilon)},
\label{eq:ds-scale-proof}
\end{equation}
and the right-hand side equals $\mathrm{DS}(X;M)\,\epsilon\,(\alpha-1)/(\alpha\,w+\epsilon)$.

For (iv), abbreviate $a=\mu^{+}(X)$, $b=\mu^{-}(X)$, and $\theta^{\pm}=n^{\pm}/(n^{\pm}+\epsilon)$, so that $\Delta^{+}=\theta^{+}a$ and $\Delta^{-}=\theta^{-}b$ by \cref{eq:delta-class}.
A direct computation gives
\begin{equation}
\mathrm{DS}-\DSbar
=\frac{2ab\,(\theta^{+}-\theta^{-})-\epsilon\,(a-b)}{(\theta^{+}a+\theta^{-}b+\epsilon)(a+b)}.
\label{eq:ds-eps-proof}
\end{equation}
Since $n^{\pm}\geq1$, both $\theta^{+}$ and $\theta^{-}$ lie in $[1/(1+\epsilon),1)$.
Hence $|\theta^{+}-\theta^{-}|<\epsilon/(1+\epsilon)$ and $\theta^{+}a+\theta^{-}b+\epsilon\geq(a+b)/(1+\epsilon)$.
The claim follows from $2ab\leq(a+b)^{2}/2$ and $|a-b|\leq a+b$.
\end{IEEEproof}

Items (i) to (iii) are the properties stated below Eq.~(3).
Item (iv) bounds the effect of $\epsilon$, which is negligible unless $\nu(X)$ is itself of the order of $\epsilon$.

\begin{corollary}[Single-neuron guarantee]
\label{cor:neuron}
Let $u$ be a neuron with $\nu(\Delta^{\mathrm{neu}}_u)>0$.
Let $\bar S_u=\DSbar(\Delta^{\mathrm{neu}}_u)$ be the score of Eq.~(6) with exact class means, and let $\bar\omega_u=\bar\omega(\Delta^{\mathrm{neu}}_u)$ be the normalized spread of the neuron.
Then
\begin{equation}
\begin{cases}
A(\{u\})\geq\dfrac{\bar S_u^{2}}{\bar S_u^{2}+\bar\omega_u}, & \text{if }\bar S_u>0,\\[2.5ex]
A(\{u\})\leq\dfrac{\bar\omega_u}{\bar S_u^{2}+\bar\omega_u}, & \text{if }\bar S_u<0.
\end{cases}
\label{eq:neuron-bound}
\end{equation}
Both $\bar S_u$ and $\bar\omega_u$ are unchanged when $\Delta^{\mathrm{neu}}_u$ is multiplied by a constant $\alpha>0$.
\end{corollary}

\begin{IEEEproof}
The response of $\{u\}$ is $\Delta^{\mathrm{neu}}_u$.
By \cref{eq:ds-exact}, its gap and spread are
\begin{equation}
\gamma=\bar S_u\,\nu(\Delta^{\mathrm{neu}}_u),\qquad
\omega=\bar\omega_u\,\nu(\Delta^{\mathrm{neu}}_u)^{2}.
\label{eq:neuron-gap}
\end{equation}
Substituting both into \cref{thm:auroc}(i) and (ii) and dividing by $\nu(\Delta^{\mathrm{neu}}_u)^{2}$ gives \cref{eq:neuron-bound}.
Multiplication by $\alpha$ scales the class means by $\alpha$ and the class variances by $\alpha^{2}$, so both ratios are unchanged.
\end{IEEEproof}

\Cref{cor:neuron} gives a single-neuron reading of the two choices in Eq.~(6).
The first choice is the sign.
A neuron with $\bar S_u<0$ has an AUROC of at most $\bar\omega_u/(\bar S_u^{2}+\bar\omega_u)$, which is below $1/2$ when $\bar S_u^{2}>\bar\omega_u$.
Ranking by $[S_u]_{+}$ places such neurons last, whereas ranking by $|S_u|$ can place them first.
The second choice is the normalization.
By \cref{thm:auroc}(iii), the AUROC of a single neuron does not change when its differences are rescaled, and neither does $\bar S_u$.
The raw gap $\gamma=\bar S_u\,\nu(\Delta^{\mathrm{neu}}_u)$, in contrast, grows with the magnitude of the neuron.
Among neurons with equal normalized spread, a larger positive $\bar S_u$ gives a larger guaranteed AUROC.

\subsection{Neuron Sets}
\label{app:sets}

For a neuron set, \cref{thm:auroc} is applied to the squared response $r_{\mathcal N}^{2}=[r_{\mathcal N,i}(p)^{2}]_{i,p}$.
Responses are nonnegative, so \cref{thm:auroc}(iii) gives $A(\mathcal N)=A(r_{\mathcal N}^{2})$.
We write $\gamma_{\mathcal N}=\gamma(r_{\mathcal N}^{2})$, $\omega_{\mathcal N}=\omega(r_{\mathcal N}^{2})$, $\DSbar_{\mathcal N}=\DSbar(r_{\mathcal N}^{2})$, and $\bar\omega_{\mathcal N}=\bar\omega(r_{\mathcal N}^{2})$ for a set, and $\gamma_u=\gamma_{\{u\}}$ for a single neuron.
For $\gamma_{\mathcal N}>0$, the lower bound of \cref{eq:auroc-lower} for the squared response is
\begin{equation}
\beta(\mathcal N)
=\frac{\gamma_{\mathcal N}^{2}}{\gamma_{\mathcal N}^{2}+\omega_{\mathcal N}}
=\frac{\DSbar_{\mathcal N}^{2}}{\DSbar_{\mathcal N}^{2}+\bar\omega_{\mathcal N}},
\label{eq:beta}
\end{equation}
where the second form follows from \cref{eq:ds-exact}.

\begin{proposition}[Adding neurons to a set]
\label{prop:sets}
Let $\mathcal N$ and $\mathcal C$ be disjoint neuron sets.

(i) The gap is additive, $\gamma_{\mathcal N\cup\mathcal C}=\gamma_{\mathcal N}+\gamma_{\mathcal C}$.
In particular, $\gamma_{\mathcal N}=\sum_{u\in\mathcal N}\gamma_u$.

(ii) The spread satisfies
\begin{equation}
\omega_{\mathcal N\cup\mathcal C}=\omega_{\mathcal N}+\omega_{\mathcal C}+2\chi_{\mathcal N,\mathcal C},
\label{eq:spread-sum}
\end{equation}
where
\begin{equation}
\chi_{\mathcal N,\mathcal C}=c^{+}(r_{\mathcal N}^{2},r_{\mathcal C}^{2})+c^{-}(r_{\mathcal N}^{2},r_{\mathcal C}^{2})
\label{eq:chi}
\end{equation}
sums the class covariances of the two squared responses.

(iii) For a target entry $(i,p)$ and a background entry $(i',p')$, let $Y_{\mathcal N}=r_{\mathcal N,i}(p)^{2}-r_{\mathcal N,i'}(p')^{2}$.
Then
\begin{equation}
\begin{aligned}
&A(\mathcal N)-A(\mathcal N\cup\mathcal C)\\
&\quad=\frac{1}{n^{+}n^{-}}\sum_{(i,p)\in\mathcal E^{+}}\ \sum_{(i',p')\in\mathcal E^{-}}
\bigl[\kappa(Y_{\mathcal N})-\kappa(Y_{\mathcal N}+Y_{\mathcal C})\bigr],
\end{aligned}
\label{eq:pairwise}
\end{equation}
and a summand is positive only if $Y_{\mathcal C}<0$ and negative only if $Y_{\mathcal C}>0$.
\end{proposition}

\begin{IEEEproof}
By \cref{eq:set-response}, at every entry,
\begin{equation}
r_{\mathcal N\cup\mathcal C,i}(p)^{2}=r_{\mathcal N,i}(p)^{2}+r_{\mathcal C,i}(p)^{2}.
\label{eq:energy-split}
\end{equation}
This is Eq.~(12) for a general pair of disjoint sets.
Class means are linear, which gives (i).
The class variance of a sum is the sum of the two class variances plus twice the class covariance, which gives (ii).
For (iii), \cref{eq:energy-split} yields $Y_{\mathcal N\cup\mathcal C}=Y_{\mathcal N}+Y_{\mathcal C}$, and \cref{eq:auroc-rank} applied to both squared responses gives \cref{eq:pairwise}.
The function $\kappa$ is nondecreasing.
Thus $Y_{\mathcal C}\geq0$ implies $\kappa(Y_{\mathcal N}+Y_{\mathcal C})\geq\kappa(Y_{\mathcal N})$, and $Y_{\mathcal C}\leq0$ implies the reverse inequality.
\end{IEEEproof}

Item (iii) is exact.
Added neurons can lower the AUROC only through pairs in which they respond more strongly at the background entry than at the target entry.
This is the mechanism noted in the neuron-budget analysis of Section~4.6: every token response grows or stays equal, yet the ranking of tokens can degrade.

\begin{lemma}[DS of a union]
\label{lem:mediant}
Let $\mathcal N_1,\ldots,\mathcal N_J$ be disjoint neuron sets with union $\mathcal N$ and $\nu(r_{\mathcal N_j}^{2})>0$ for every $j$.
Then
\begin{equation}
\DSbar_{\mathcal N}=\sum_{j=1}^{J}w_j\,\DSbar_{\mathcal N_j},\qquad
w_j=\frac{\nu(r_{\mathcal N_j}^{2})}{\sum_{k=1}^{J}\nu(r_{\mathcal N_k}^{2})}.
\label{eq:mediant}
\end{equation}
Consequently, $\DSbar_{\mathcal N}$ lies between $\min_j\DSbar_{\mathcal N_j}$ and $\max_j\DSbar_{\mathcal N_j}$.
\end{lemma}

\begin{IEEEproof}
Applying \cref{eq:energy-split} repeatedly gives $r_{\mathcal N}^{2}=\sum_j r_{\mathcal N_j}^{2}$ at every entry.
Class means are linear, so
\begin{equation}
\gamma_{\mathcal N}=\sum_{j=1}^{J}\gamma_{\mathcal N_j},\qquad
\nu(r_{\mathcal N}^{2})=\sum_{k=1}^{J}\nu(r_{\mathcal N_k}^{2}).
\label{eq:mediant-proof}
\end{equation}
By \cref{eq:ds-exact}, $\gamma_{\mathcal N_j}=\DSbar_{\mathcal N_j}\,\nu(r_{\mathcal N_j}^{2})$.
Dividing the first sum by the second yields \cref{eq:mediant}.
The weights are nonnegative and sum to one, which gives the bounds.
\end{IEEEproof}

\begin{proposition}[Sparse and full readout]
\label{prop:sparse-full}
Let $\mathcal N^{*}$ and its complement $\mathcal N^{*c}$ be nonempty, with $\nu(r_{\mathcal N^{*}}^{2})>0$ and $\nu(r_{\mathcal N^{*c}}^{2})>0$, and let $\lambda=\nu(r_{\mathcal N^{*}}^{2})/\nu(r_{\mathcal N_{\mathrm{full}}}^{2})$.

(i) The full readout satisfies $\lambda\in(0,1)$ and
\begin{equation}
\DSbar_{\mathcal N_{\mathrm{full}}}
=\lambda\,\DSbar_{\mathcal N^{*}}+(1-\lambda)\,\DSbar_{\mathcal N^{*c}}.
\label{eq:sparse-full}
\end{equation}

(ii) $\DSbar_{\mathcal N^{*}}\geq\DSbar_{\mathcal N_{\mathrm{full}}}$ if and only if $\DSbar_{\mathcal N^{*}}\geq\DSbar_{\mathcal N^{*c}}$.
This holds when every neuron has $\nu(r_{\{u\}}^{2})>0$ and $\DSbar_{\{u\}}\geq\DSbar_{\{v\}}$ for all $u\in\mathcal N^{*}$ and $v\in\mathcal N^{*c}$.

(iii) If $\DSbar_{\mathcal N^{*}}\geq\DSbar_{\mathcal N_{\mathrm{full}}}>0$ and $\bar\omega_{\mathcal N^{*}}\leq\bar\omega_{\mathcal N_{\mathrm{full}}}$, then $\beta(\mathcal N^{*})\geq\beta(\mathcal N_{\mathrm{full}})$.
\end{proposition}

\begin{IEEEproof}
For (i), $\mathcal N^{*}$ and $\mathcal N^{*c}$ partition $\mathcal N_{\mathrm{full}}$, which is Eq.~(12).
\Cref{lem:mediant} with $J=2$ gives \cref{eq:sparse-full} with $w_1=\lambda$ and $w_2=1-\lambda$, and both weights are positive.
For (ii), \cref{eq:sparse-full} gives
\begin{equation}
\DSbar_{\mathcal N_{\mathrm{full}}}-\DSbar_{\mathcal N^{*}}
=(1-\lambda)\bigl(\DSbar_{\mathcal N^{*c}}-\DSbar_{\mathcal N^{*}}\bigr),
\label{eq:sparse-full-diff}
\end{equation}
with $1-\lambda>0$.
For the sufficient condition, \cref{lem:mediant} applied within $\mathcal N^{*}$ and within $\mathcal N^{*c}$ gives
\begin{equation}
\DSbar_{\mathcal N^{*}}\geq\min_{u\in\mathcal N^{*}}\DSbar_{\{u\}}
\geq\max_{v\in\mathcal N^{*c}}\DSbar_{\{v\}}\geq\DSbar_{\mathcal N^{*c}}.
\label{eq:sparse-full-order}
\end{equation}
For (iii), the second form of \cref{eq:beta} increases with $\DSbar_{\mathcal N}>0$ and decreases with $\bar\omega_{\mathcal N}$.
\end{IEEEproof}

The sparse readout is therefore more selective than the full readout exactly when the discarded neurons are, in aggregate, less selective than the retained ones.
Its AUROC guarantee is at least that of the full readout when, in addition, its normalized spread is not larger.

\subsection{Neuron Budget}
\label{app:budget}

\begin{corollary}[Budget criterion]
\label{cor:budget}
Let $\mathcal N$ and $\mathcal C$ be disjoint neuron sets with $\gamma_{\mathcal N}>0$, $\gamma_{\mathcal N}+\gamma_{\mathcal C}>0$, and $\omega_{\mathcal N}>0$.
Then $\beta(\mathcal N\cup\mathcal C)>\beta(\mathcal N)$ if and only if
\begin{equation}
\Bigl(1+\frac{\gamma_{\mathcal C}}{\gamma_{\mathcal N}}\Bigr)^{2}
>1+\frac{\omega_{\mathcal C}+2\chi_{\mathcal N,\mathcal C}}{\omega_{\mathcal N}}.
\label{eq:budget-criterion}
\end{equation}
In particular, $\beta(\mathcal N\cup\mathcal C)\leq\beta(\mathcal N)$ whenever $\gamma_{\mathcal C}\leq0$ and $\omega_{\mathcal C}+2\chi_{\mathcal N,\mathcal C}\geq0$.
\end{corollary}

\begin{IEEEproof}
Both denominators in \cref{eq:beta} are positive, so $\beta(\mathcal N\cup\mathcal C)>\beta(\mathcal N)$ holds if and only if
\begin{equation}
\gamma_{\mathcal N\cup\mathcal C}^{2}\,\omega_{\mathcal N}>\gamma_{\mathcal N}^{2}\,\omega_{\mathcal N\cup\mathcal C}.
\label{eq:budget-cross}
\end{equation}
Substituting \cref{prop:sets}(i) and (ii) and dividing by $\gamma_{\mathcal N}^{2}\,\omega_{\mathcal N}>0$ gives \cref{eq:budget-criterion}.
If $\gamma_{\mathcal C}\leq0$, then $0<1+\gamma_{\mathcal C}/\gamma_{\mathcal N}\leq1$, and the left-hand side is at most one.
If also $\omega_{\mathcal C}+2\chi_{\mathcal N,\mathcal C}\geq0$, the right-hand side is at least one, and the criterion fails.
\end{IEEEproof}

The two sides of \cref{eq:budget-criterion} are $\gamma_{\mathcal N\cup\mathcal C}^{2}/\gamma_{\mathcal N}^{2}$ and $\omega_{\mathcal N\cup\mathcal C}/\omega_{\mathcal N}$.
The added neurons therefore strengthen the guarantee only if they enlarge the squared gap by a greater factor than the spread.
With $\mathcal N=\mathcal N^{*}$ and $\mathcal C=\mathcal N^{*c}$, the criterion compares the sparse readout with the full readout of Eq.~(12).
With $\mathcal N=\mathcal N_K$ and $\mathcal C=\mathcal N_{K'}\setminus\mathcal N_K$, it compares two budgets $K<K'$ along the DS ranking.
Neurons that add spread without adding gap weaken the guarantee, and a finite budget is then preferable to all $U$ neurons.

The opposite case, in which the added neurons carry comparable positive gaps, is captured by the following idealized pool statistics.

\begin{proposition}[Saturation with equal statistics]
\label{prop:equal}
Suppose every $u\in\mathcal N_K$ has $\gamma_u=\bar\gamma>0$ and $\omega^{\pm}(r_{\{u\}}^{2})=\sigma_{\pm}^{2}$, and every pair $u\neq v$ in $\mathcal N_K$ has $c^{\pm}(r_{\{u\}}^{2},r_{\{v\}}^{2})=\rho\,\sigma_{\pm}^{2}$ with $\rho\in[0,1)$.
Let $\sigma^{2}=\sigma_{+}^{2}+\sigma_{-}^{2}$.
Then
\begin{equation}
\beta(\mathcal N_K)
=\frac{\bar\gamma^{2}}{\bar\gamma^{2}+\rho\,\sigma^{2}+(1-\rho)\,\sigma^{2}/K}.
\label{eq:equal-beta}
\end{equation}
This value increases with $K$ toward $\bar\gamma^{2}/(\bar\gamma^{2}+\rho\,\sigma^{2})$.
For $\delta_K\in(0,1)$, it reaches a fraction $1-\delta_K$ of this limit once
\begin{equation}
K\geq\frac{(1-\delta_K)(1-\rho)\,\sigma^{2}}{\delta_K\,(\bar\gamma^{2}+\rho\,\sigma^{2})}.
\label{eq:equal-k}
\end{equation}
\end{proposition}

\begin{IEEEproof}
By \cref{prop:sets}(i), $\gamma_{\mathcal N_K}=K\bar\gamma$.
By the bilinearity of $c^{\pm}$ and \cref{eq:energy-split},
\begin{equation}
\begin{aligned}
\omega^{\pm}(r_{\mathcal N_K}^{2})
&=\sum_{u,v\in\mathcal N_K}c^{\pm}(r_{\{u\}}^{2},r_{\{v\}}^{2})\\
&=K\sigma_{\pm}^{2}+K(K-1)\rho\,\sigma_{\pm}^{2},
\end{aligned}
\label{eq:equal-var}
\end{equation}
so $\omega_{\mathcal N_K}=K\sigma^{2}[1+(K-1)\rho]$.
Substituting into \cref{eq:beta} gives
\begin{equation}
\beta(\mathcal N_K)=\frac{K^{2}\bar\gamma^{2}}{K^{2}\bar\gamma^{2}+K\sigma^{2}[1+(K-1)\rho]}.
\label{eq:equal-beta-proof}
\end{equation}
Dividing by $K^{2}$ and using $[1+(K-1)\rho]/K=\rho+(1-\rho)/K$ gives \cref{eq:equal-beta}.
The term $(1-\rho)\sigma^{2}/K$ decreases with $K$, which gives the monotonicity and the limit.
Let $a=\bar\gamma^{2}+\rho\,\sigma^{2}$ and $b=(1-\rho)\,\sigma^{2}$.
The ratio of \cref{eq:equal-beta} to its limit is $a/(a+b/K)$, and
\begin{equation}
\frac{a}{a+b/K}\geq1-\delta_K
\iff
K\geq\frac{(1-\delta_K)\,b}{\delta_K\,a},
\label{eq:equal-k-proof}
\end{equation}
which is \cref{eq:equal-k}.
\end{IEEEproof}

Under equal statistics, the distance of the guarantee from its limit decays as $1/K$, so a finite budget comes within any tolerance of the best value.
This matches the rule of Eq.~(7), which keeps the smallest budget whose calibration AUROC lies within a fraction $\delta_K$ of the maximum.
Together, \cref{prop:equal,cor:budget} describe the two regimes of a DS ranking: neurons that carry comparable positive gaps raise the guarantee with diminishing returns, and neurons that add spread without gap lower it.

\subsection{Scope}
\label{app:scope}

These results are finite-sample statements about the pool on which the statistics are computed.
They do not describe how a set calibrated on $\mathcal D_{\mathrm{cal}}$ behaves on test pairs.
Such statements require generalization bounds for the AUROC~\cite{agarwal2005generalization}, and Table~4 measures this transfer empirically.
\Cref{thm:auroc} is a worst-case bound and can lie well below the measured AUROC.
\Cref{prop:sparse-full,cor:budget} compare guarantees and selectivities, not AUROC values, and the exact comparison is \cref{prop:sets}(iii).
\Cref{prop:equal} assumes idealized equal statistics and describes a trend rather than a measured curve.
The score in Eq.~(6) ranks neurons by a contrast of first moments, to which \cref{cor:neuron} applies.
The gap of the $\ell_2$ readout instead sums the second-moment gaps $\gamma_u$, and \cref{lem:mediant,prop:sparse-full} use the DS of squared differences.
The two orderings need not agree, and features ranked one at a time need not form the best subset~\cite{guyon2003introduction}.
Eq.~(7) therefore sets the budget from the AUROC of the set-level readout itself.
For audio and ECG, \cref{thm:auroc} applies with samples as entries and the pooled score of Eq.~(9).
The additivity in \cref{prop:sets,lem:mediant} holds only at the token level.

\end{document}